\pdfoutput=1

\documentclass[10pt,twocolumn,letterpaper]{article}

\usepackage[pagenumbers]{cvpr}

\usepackage[table]{xcolor}
\usepackage{graphicx}
\usepackage{microtype}
\usepackage{amsmath}
\usepackage{amssymb}
\usepackage{booktabs}
\usepackage{tabularx}
\usepackage{placeins}
\usepackage{subcaption}
\usepackage{tikz}
\usetikzlibrary{arrows.meta,positioning,fit,calc}
\usepackage[T1]{fontenc}

\definecolor{papergray}{HTML}{F3F5F6}

\makeatletter
\renewcommand\paragraph{\@startsection{paragraph}{4}{\z@}%
{3.5pt \@plus 1pt \@minus 1pt}{-1em}{\normalfont\normalsize\bfseries}}
\makeatother

\definecolor{cvprblue}{rgb}{0.21,0.49,0.74}
\usepackage[pagebackref,breaklinks,colorlinks,allcolors=cvprblue]{hyperref}

\newcommand{\datasetname}{\textsc{Atlas through Time}\xspace}
\newcommand{\methodname}{\textsc{MapAligner}\xspace}

\newcommand{\pairsO}{\ensuremath{\mathcal{O}}\xspace}
\newcommand{\pairsU}{\ensuremath{\mathcal{U}}\xspace}
\newcommand{\pairsA}{\ensuremath{\mathcal{A}}\xspace}

\title{Where on Earth Was That? Aligning Maps through Time}

\author{%
Hua Zhou\textsuperscript{*\,2}\quad
Junho Kim\textsuperscript{*\,1}\quad
Junhyeong Cho\textsuperscript{1}\quad
Hadar Averbuch-Elor\textsuperscript{1}\\
\textsuperscript{1}Cornell University\qquad
\textsuperscript{2}University of Wisconsin--Madison\\
{\small\urlstyle{tt}\projectpage}%
}

\newcommand{\projectpage}{\url{https://cornell-vailab.github.io/AtlasThroughTime/}}

\begin{document}
\twocolumn[{%
\renewcommand\twocolumn[1][]{#1}%
\maketitle
\begin{center}
  \centering
  \captionsetup{type=figure}
  \includegraphics[width=\textwidth]{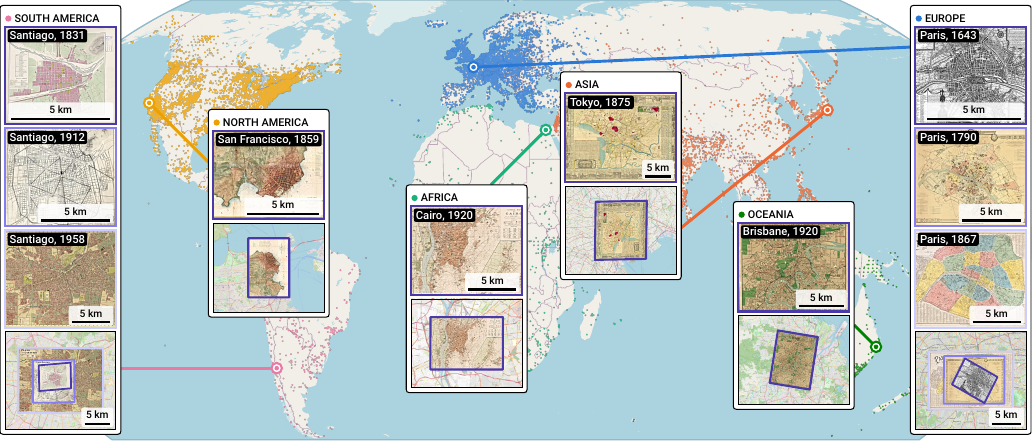}
  \vspace{-0.6em}
  \captionof{figure}{
  We introduce \datasetname{}, a large-scale dataset of maps spanning diverse countries and eras, paired with modern maps that anchor them to a common geographic coordinate system. These grounded maps provide point-level supervision for learning accurate map alignment. Dots indicate the maps in our dataset, with colors denoting their continent.
  Modern maps \copyright{} OpenStreetMap contributors. Historical maps via MapWarper and Wikimedia Commons; per-map sources and licenses on the project page.}
  \label{fig:teaser}
\end{center}

}]
{\renewcommand\thefootnote{*}\footnotetext[0]{Equal contribution.}}

\begin{abstract}
From Ptolemy's world map to Google Maps, maps have served for centuries as one of the most fundamental representations for depicting geographic reality. Yet for maps spanning diverse geographic regions and eras, answering a seemingly simple question—``where on Earth was that?''—remains challenging, as their alignment with modern geographic coordinates still relies heavily on manually identified correspondences.
To address this challenge, we introduce a new dataset, \datasetname{}, that assembles maps depicting places  around the world across several centuries into an atlas grounded to modern geographic coordinates through crowdsourced point correspondences.
Building on our dataset, we propose \methodname{}, a fully automated coarse-to-fine pipeline that uses a multimodal large language model for coarse geographic localization and a fine-tuned 2D foundation model for estimating fine-grained correspondences. We demonstrate that our approach outperforms existing methods and generalizes to unseen cartographic styles, even supporting direct alignment between maps drawn in different eras, despite being trained only to match historical maps with modern maps rendered in a single style. Moreover, we show that our method can bootstrap its own training using predicted correspondences from additional maps that lack ground-truth point matches, yielding further improvements in alignment accuracy.
\end{abstract}

\section{Introduction}
\label{sec:intro}
\begin{figure*}[t]
  \centering
  \includegraphics[width=\textwidth]{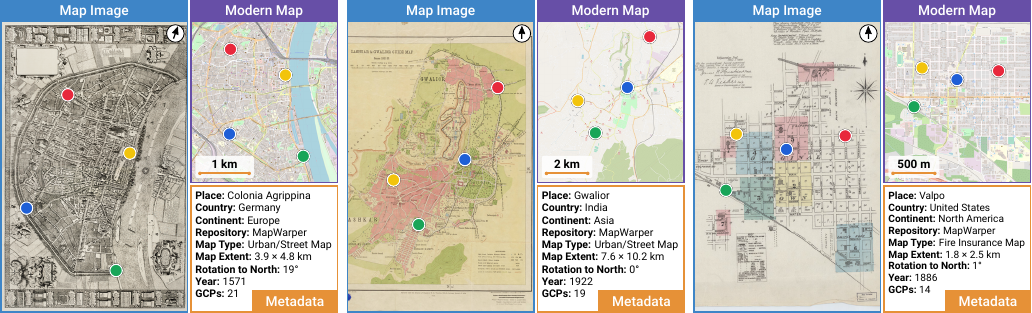}
  \vspace{-1.2em}
  \caption{\textbf{Samples of \datasetname{}.}
   Each sample consists of a map image, its modern map rendered over its bounding box, and metadata.
   Colored circles mark the ground control points (GCPs), keypoint matches that users placed on both maps. The arrow points north on the map image, and the bar gives the scale.
   \emph{Rotation to north} is the angle between the map image's up direction and north under an affine fit to the GCPs, and the map type is predicted by an MLLM (Sec.~\ref{sec:dataset-collection}). Historical maps via MapWarper; per-map sources and licenses on the project page.
   }
  \label{fig:dataset-samples}
  \vspace{-1.5em}
\end{figure*}

For centuries, cartographers have mapped and remapped the world, leaving behind a rich visual record of places across different eras. These maps reveal, for instance, how Paris in the early 1600s was a dense maze of streets surrounded by fortifications, with open fields stretching just beyond—a striking contrast to the sprawling metropolis we know today (Figure \ref{fig:teaser}). Hundreds of thousands of such historical maps are accessible through digital archives~\cite{oldmapsonline,sanborn_auto}, yet connecting them to a common geographic reference remains a labor-intensive manual process, leaving much of the geographic information they capture across time essentially untapped.

In this work, we aim to automate the alignment of maps from around the world and across different eras to a shared geographic reference. We adopt modern-day maps as this common anchor, leveraging existing mapping platforms that can render such maps for virtually any location on Earth. To localize historical maps within this vast search space, we first investigate whether multimodal large language models (MLLMs) possess sufficient geographic knowledge to estimate the geographic footprint of historical maps. We find that these models can effectively narrow the search from the entire globe to an approximate geographic region. However, existing models struggle with precise alignment, which requires identifying corresponding points across maps that often differ dramatically in style and depict geographic structures that have changed substantially over time.

A major obstacle to learning such fine-grained correspondences is the lack of suitable training data.
Despite the abundance of digitized historical maps, prior works~\cite{wu2026deep,vaienti2025georeferencing,auto_georeference_ocr_llm} collected datasets covering specific cities or regions, and have not attempted to compile correspondences at earth scale.
To address this gap, we introduce \datasetname{}, a dataset built from over 45K historical maps collected around the globe from public archives, together with crowd-sourced correspondences to modern geographic coordinates. Of these, we identify over 10K maps with reliable correspondences for training and evaluation, including test sets spanning 32 countries unseen during training.

Building on our dataset, we propose \methodname{}, a fully automated coarse-to-fine pipeline that precisely aligns maps from any era to their corresponding modern-day maps. Our pipeline combines MLLM-based coarse localization with fine-grained correspondence matching using DINOv3~\cite{dinov3} features, which we fine-tune on our dataset to enable matching across cartographic styles and eras. We then use mutual nearest-neighbor matching to select candidate point correspondences in the learned feature space, from which we robustly estimate an affine transformation that aligns the two maps.

Extensive experiments demonstrate that our approach outperforms MLLMs, image matching methods~\cite{loftr,sift}, and prior approaches tailored for  map correspondence estimation~\cite{wu2026deep,vaienti2025georeferencing}. Interestingly, although trained only to match historical maps with modern maps rendered in a single cartographic style, our learned features generalize to alternative map styles and even support direct alignment between historical maps of the same place drawn in different eras. We further demonstrate that our method can bootstrap its own training by using predicted correspondences as supervision for additional maps that lack reliable GCP annotations, yielding substantial improvements in alignment accuracy across our held-out test sets. Together, these results pave the way for automatically grounding vast collections of historical maps to a shared geographic reference, opening new opportunities for studying how places have evolved over time. We will make our code, the \datasetname{} dataset and our trained models publicly available.

\section{Related Work}
\label{sec:related-work}

\paragraph{Maps in Computer Vision}
Maps have been widely used in computer vision as conditioning signals for 2D and 3D generation and as geometric references for localization.
For generation, prior works synthesize city-scale street views whose layout follows a street map~\cite{deng2024streetscapes}, lift bird's-eye-view semantic maps to unbounded 3D cities~\cite{infinicity,city_dreamer,xie2026citydreamer4d}, or generate and edit urban layouts of buildings and city blocks~\cite{aliaga_coho,aliaga_urbane}.
For localization, prior works embed ground-level images and map tiles into a shared space~\cite{you_are_here}, or match a bird's-eye view inferred from an image against OpenStreetMap around a coarse GPS prior~\cite{sarlin2023orienternet}.
Our work is closer to the latter, but instead of localizing ground-level photographs within a bounded region, we align \emph{maps from any era} to the modern map reference, which involves a large search space and large variations in appearance and style.

\paragraph{Benchmarks and Methods for Georeferencing}
Aligning a map from an arbitrary era to a modern reference map is commonly referred to as \emph{georeferencing} in the cartography literature~\cite{vaienti2025georeferencing}.
Existing platforms often rely on users to manually select matching keypoints, known as \emph{ground control points} (GCPs), between a scanned map and the modern map~\cite{mapwarper}.
The labor-intensive nature of manual georeferencing~\cite{wu2026deep,luft2021automatic} has motivated the development of benchmarks and methods for automatic georeferencing.
On the benchmarking side, existing works have limited scale and coverage.
To illustrate, the recently released DARPA map georeferencing benchmark~\cite{darpa_goldman2025extracting}, one of the largest benchmarks previously studied, contains around 1k maps covering only the U.S.
Other prior datasets for georeferencing have a much smaller scale, with only a dozen to a few hundred maps~\cite{howe2019deformable,sanborn_auto,auto_georeference_ocr_llm,shamji2019georeferenced}.
In contrast, our \datasetname{} contains over 45k maps from various eras worldwide, each grounded to the modern map through crowd-sourced GCPs, with  over 10k maps spanning more than 140 countries for training and evaluation.

On the methods side, several works automate georeferencing assuming the rough location of the map is known, either from the sheet index of a map series~\cite{luft2021automatic,meijers2024mapping} or from an approximate initial alignment found by matching the place names on the map to a gazetteer~\cite{howe2019deformable}.
Others aim to match a map to already-georeferenced maps of the same area~\cite{vaienti2025georeferencing,wu2026deep}.
Fully automated pipelines exist for specific map types, but they rely on printed text that ties the map to known coordinates, such as place names or latitude and longitude labels~\cite{li2020automatic,sanborn_auto,auto_georeference_ocr_llm}.
Most importantly, each of these methods is developed and evaluated on maps from one or two countries, mostly from a single map series or city.
In contrast, our method aligns maps of varying types and eras from anywhere on Earth without any prior information.

\paragraph{Cross-Modal Feature Matching and Alignment}
Many recent works find correspondences across modalities, aligning images or 3D reconstructions to textured meshes~\cite{meshloc,meshvpr} and 3D models from geospatial platforms~\cite{Cohen_2026_CVPR}.
Closer to our domain are floorplans, a fundamental component for defining the structure of buildings~\cite{waffle}, which prior works match to floorplans drawn in other modalities~\cite{anadon2026multimodal}, images~\cite{howard2021lalaloc,howard2022lalaloc++,Grader_2025_ICCV,huang2025c3po}, or density maps of 3D reconstructions~\cite{cho2026scenealigner3dgroundedfloorplanlocalization}.
Many of these works leverage image foundation model features~\cite{dinov2,dinov3,stable_diffusion} to find cross-modal correspondences~\cite{cho2026scenealigner3dgroundedfloorplanlocalization,anadon2026multimodal}, as these features are robust to variations in the input domain~\cite{tang2023emergent}.
Building on these insights, we tackle map alignment across time by adapting DINOv3~\cite{dinov3} features to our task using correspondences from our dataset.

\section{\datasetname{} Dataset}
\label{sec:dataset}
\begin{figure}[t]
  \centering
  \includegraphics[width=\linewidth]{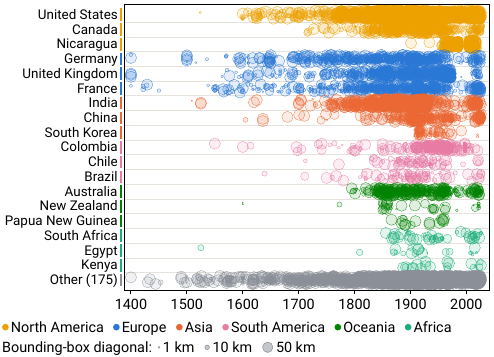}
    \vspace{-1.2em}
    \caption{\textbf{Span of \datasetname{}.} We show maps in our dataset as a circle placed at its year and country, with its area proportional to its bounding-box diagonal.
    Here, we show the three countries per continent with the most dated maps.
    }
    \label{fig:dataset-span}
    \vspace{-1.5em}
\end{figure}

\datasetname{} pairs maps over time with modern maps that anchor them to a common geographic coordinate system (Fig.~\ref{fig:dataset-samples}).
Each map comes with ground control points (GCPs), which are pixels manually labeled by users on the map scan and linked to a corresponding longitude and latitude on the modern map.
Based on the GCPs, we render a modern map covering the same region.

Below we describe how we collect the \emph{full dataset} of maps with GCPs and paired modern maps (Sec.~\ref{sec:dataset-collection}), select from it the \emph{reliable subset} of maps with reliable correspondences (Sec.~\ref{sec:dataset-filtering}), and summarize the resulting dataset (Sec.~\ref{sec:dataset-stats}).

\subsection{Dataset Collection}
\label{sec:dataset-collection}
Our data consists of maps from various eras, collected from the MapWarper~\cite{mapwarper} and Wikimaps Warper~\cite{wikimapsWarper} repositories, together with the GCPs that ground each map to the modern map.
Users of these repositories georeference a scanned map by marking points on the scan and the same places on a modern map, so that each GCP links a pixel of the scan to a longitude and latitude on earth.
Through the public APIs of both repositories, we collect nearly 90{,}000 map records, each containing the map's title, year, image size, bounding box (the longitude and latitude extent of the map), and GCPs.
We then drop invalid records, such as those without a valid bounding box or with an image side below 500\,px, which leaves about 74{,}000 map records.

For each remaining record, we pair the raw map scan with a corresponding modern map rendered from OpenStreetMap~\cite{openstreetmap} in projection~\cite{epsg3857} over its latitude--longitude bounding box~\cite{epsg4326}.
Projecting the longitude and latitude of each GCP onto this render turns it into a crowd-sourced, pixel-level correspondence between the map image and its modern map, where details are deferred to the supplementary material.
We further filter the initial map records based on their semantic context.
Specifically, we leverage a multi-modal LLM, Qwen2.5-VL-7B-Instruct~\cite{bai2025qwen25vltechnicalreport} to label each map with its content type (e.g., map, aerial photo, floor plan) and map type, and using these labels we remove records that are not maps (e.g., sketches or satellite images).
After this process, we obtain the \emph{full dataset} of 45{,}873 maps, each paired with a corresponding modern map.

\subsection{Selecting Maps with Reliable Correspondences}
\label{sec:dataset-filtering}
Training and evaluating map alignment requires accurate correspondences between each map and its modern map.
However, the crowd-sourced GCPs in the full dataset are noisy, as some points are misplaced and some maps exhibit distortions that a single affine transform cannot explain.
We therefore select the \emph{reliable subset} of maps whose GCPs are geometrically consistent, from which we build our training and test splits.
Specifically, we treat the GCPs of each map as keypoint matches between the map image and its modern map, fit an affine transform with RANSAC~\cite{ransac}, and reject maps whose leave-$K$-out GCP error exceeds a threshold.
We also remove excessively large or small maps, keeping maps with bounding-box diagonals between 0.5 and 60\,km, which leaves about 11k candidate pairs.

We split these pairs by country so that no country appears in both the training and test splits, and manually verify the test split, resulting in 10{,}000 training and 375 test pairs.
To evaluate alignment beyond the setting seen during training, we additionally construct three versions of the test split:
(i) \emph{Standard}, where each map is paired with its modern map reference in the standard OpenStreetMap~\cite{openstreetmap} rendering style used for training,
(ii) \emph{Cross-Style}, where the modern map is rendered in ten other OpenStreetMap styles, and
(iii) \emph{Cross-Era}, where the reference modern map is replaced by another test map of the same region drawn at a different time, forming 140 pairs whose bounding box footprints overlap (IoU $> 0.5$).
Further details on the dataset construction process are provided in the supplementary material.

\subsection{Dataset Statistics}
\label{sec:dataset-stats}
Our full dataset consists of 45{,}873 maps from various eras, each grounded to the modern map by its GCPs.
Its reliable subset holds 10{,}375 maps, split into 10{,}000 training maps from 110 countries with 157{,}489 GCPs (a median of 9 per map) and 375 manually verified test maps from 32 countries with 7{,}170 GCPs (a median of 12 per map).
The maps cover areas from a few city blocks to an entire metropolitan region (a median bounding-box diagonal of 10.4\,km), where the reliable subset keeps the diagonals between 0.5 and 60\,km.
They also span several centuries: of the 21{,}712 maps with a year on record, most were drawn in the 19th and 20th centuries, with some dating back to the 14th century (Fig.~\ref{fig:dataset-span}).
Fig.~\ref{fig:dataset-samples} shows three samples with their metadata, which differ in era, location, orientation, and size.
We provide further details in the supplementary material.

\section{\methodname{}: Aligning Maps through Time}
\label{sec:method}

\begin{figure*}[t]
  \centering
  \includegraphics[width=\textwidth]{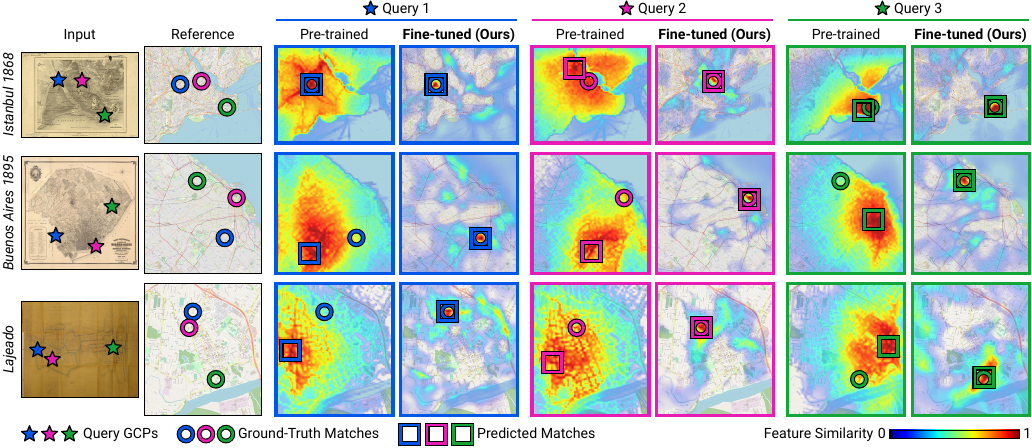}
  \vspace{-1.2em}
  \caption{\textbf{Contrastive fine-tuning.}
  For query GCPs (stars) on each input map, we show the cosine similarity of each query's feature to every location on the modern map before and after fine-tuning, with the ground-truth matches as rings.
  Pre-trained features respond to large parts of the map or show erroneous peaks, while fine-tuned features peak at the correct location. Historical maps via MapWarper; per-map sources and licenses on the project page.
  }
  \label{fig:finetune-heatmaps}
  \vspace{-1.5em}
\end{figure*}

\paragraph{Overview}
Our method takes as input a map image $I_h$, drawn at any point in time, and aligns $I_h$ to the modern map with a coarse-to-fine approach.
First, in the \textit{coarse localization} step, our method prompts a multi-modal LLM (MLLM) to predict the map's geographic bounding box, from which we render the modern map crop $I_m$ using open-source streetmaps~\cite{openstreetmap}.
The initial estimation is then refined in the \textit{correspondence-based alignment} step, where we use fine-tuned DINOv3~\cite{dinov3} features to find correspondences between $I_h$ and $I_m$, and align them via RANSAC~\cite{ransac}.

\subsection{Coarse Localization Using MLLMs}\label{sec:arxiv-coarse-localization-using-mllms}
To achieve coarse localization from the target map image $I_h$ alone, we prompt a multi-modal LLM~\cite{Gemini37Flash2026} to predict the map's geographic extent \emph{on Earth} as a bounding box.
Formally, for the input map $I_h$, the MLLM predicts its geographic bounds, i.e., the maximum and minimum latitude and longitude~\cite{epsg4326}.
Since our search space spans the entire globe across unknown scales, applying conventional visual place recognition methods (e.g., CLIP~\cite{clip}, EarthLoc~\cite{Berton_CVPR_2024_EarthLoc}) would require densely rendering and indexing modern map tiles across various locations and zoom levels, which is compute- and storage-intensive. In contrast, MLLMs have \emph{compressed} knowledge of geographic data, enabling coarse localization without costly global-scale database construction.
Given the coarse localization, we render the corresponding modern map crop $I_m$ from open-source streetmap platforms~\cite{openstreetmap} similar to the process explained in Sec.~\ref{sec:dataset}. During rendering, we select the minimum zoom level at which the rendered region reaches at least 2{,}048\,px along its longer side.
We defer further details and comparisons against alternative approaches to the supplementary material.

Empirically, we find that our MLLM-based coarse localization provides reasonable initial estimates of the input map's location and extent.
Nevertheless, MLLMs alone are insufficient for accurate alignment: the bounding box estimates are still a crude approximation of the map's placement, and when we additionally prompt MLLMs to predict correspondences between maps in Sec.~\ref{sec:experiments}, the results were not accurate enough for fine-grained alignment.
We therefore combine image foundation model features learned from internet-scale data (DINOv3~\cite{dinov3}), which can reason about pixel-level relationships between related modalities, with the training samples from our \datasetname{} dataset, in which every map is grounded to its paired modern map.

\subsection{Correspondence-Based Alignment}\label{sec:arxiv-correspondence-based-alignment}
\paragraph{Local Feature Matching for Alignment}
Following the initial \emph{coarse localization} step, we perform \emph{correspondence-based alignment} between the input map $I_h$ and its rendered modern map reference $I_m$.
Specifically, we extract DINOv3~\cite{dinov3} features at each image patch, find patch-wise correspondences via mutual nearest neighbor matching~\cite{mutual_nn} in feature space, and run RANSAC~\cite{ransac} to estimate an affine map that connects the input maps.
Despite this simple formulation, we find that pre-trained features originally trained on internet photos fail to generalize to maps drawn at different times.
We hypothesize this stems from insufficient exposure to maps across different eras, which undergo substantial changes over time, and thus opt to fine-tune the model by learning grounding against modern maps.

\paragraph{Fine-tuning on Modern-Map-Grounded Data}
Using the training split of our \datasetname{} dataset, where the GCPs ground every map to its paired modern map, we fine-tune the 2D foundation model (DINOv3~\cite{dinov3}) features using contrastive learning~\cite{infonce}.
To retain the prior knowledge learned from internet-scale data while adapting the model to our task, we apply low-rank adaptation (LoRA~\cite{lora}) to the attention projections across all 12 blocks of the DINOv3 ViT-B/16~\cite{vit} backbone, which is shared to encode both input and modern maps.
Formally, let $W_0 \in \mathbb{R}^{d_{\mathrm{out}} \times d_{\mathrm{in}}}$ denote the pre-trained DINOv3 weight of each attention projection, which maps a $d_{\mathrm{in}}$-dimensional input to a $d_{\mathrm{out}}$-dimensional output.
We keep $W_0$ frozen and learn a low-rank update, so that the effective weight becomes $W = W_0 + \frac{\alpha}{r} B A$, where $B \in \mathbb{R}^{d_{\mathrm{out}} \times r}$ and $A \in \mathbb{R}^{r \times d_{\mathrm{in}}}$ are the only trainable parameters, $r$ is the rank of the update, and $\alpha$ is a scaling factor; we set $r = \alpha = 16$.

Under this setup, we impose an InfoNCE~\cite{infonce} loss which enforces similar features for corresponding locations in the input and modern maps while pushing apart non-matching locations.
To illustrate, consider a training pair with $K$ GCP correspondences (i.e., \emph{keypoint matches}) $(\mathbf{p}_k, \mathbf{q}_k)$ where $\mathbf{p}_k$ and $\mathbf{q}_k$ come from the input and modern map, respectively.
Denoting $\mathbf{u}_k$ and $\mathbf{v}_k$ as the L2-normalized features bilinearly interpolated from the patch-wise DINOv3 feature maps, the InfoNCE loss between the input and modern map is
\begin{equation}
    \mathcal{L}_{i \rightarrow m} = -\frac{1}{K} \sum_{k=1}^{K} \log \frac{\exp(\mathbf{u}_k^{\top} \mathbf{v}_k / \tau)}{\sum_{l=1}^{K} \exp(\mathbf{u}_k^{\top} \mathbf{v}_l / \tau)},
    \label{eq:infonce}
\end{equation}
where $\tau=0.07$ is a temperature parameter.
Note from Eq.~\ref{eq:infonce} the other GCPs from the same pair are treated as negatives.
Our final training loss is the bidirectional, namely $\mathcal{L} = \frac{1}{2} (\mathcal{L}_{i \rightarrow m} + \mathcal{L}_{m \rightarrow i})$.
After fine-tuning, the resulting features can correctly associate corresponding locations in input and modern maps, as shown in Fig.~\ref{fig:finetune-heatmaps}.
Despite only training against modern maps in a single style, in Sec.~\ref{sec:experiments} we show that the learned features can generalize beyond this setting.
Specifically, the features can align maps from arbitrary eras to modern maps rendered in other cartographic styles, and even match two maps of the same place from different timeframes directly.
Further, training on additional maps outside the training split improves the correspondence-based alignment performance, as explained in Sec.~\ref{sec:pseudo-labeling}.

\section{Experiments}
\label{sec:experiments}
\subsection{Experiment Setup}
\label{sec:setup}
\paragraph{Implementation Details}
We use Gemini 3.7 Flash~\cite{geminiteam2025geminifamilyhighlycapable,Gemini37Flash2026} for coarse localization.
For correspondence-based alignment, we train DINOv3~\cite{dinov3} with LoRA for 10 epochs using AdamW~\cite{kingma2015adam,loshchilov2019decoupledweightdecayregularization} with a learning rate of $5 \times 10^{-5}$.
During training, we apply data augmentation such as random rotations of the input map, zooming out and cropping the modern map, color jitter, and horizontal flips.
For matching, we resize  maps to $1024 \times 1024$ resolution and run RANSAC with an inlier threshold of 8\,px.

\paragraph{Baselines}
As fully automated alignment of maps from arbitrary eras is a previously unstudied problem, we compare \methodname{} against variants that replace its correspondence-based alignment step while keeping its coarse localization step fixed, and evaluate variants of the coarse step in the supplementary material.
To examine whether MLLMs alone suffice for fine-grained alignment, we prompt Gemini 3.7 Flash to pick corresponding GCPs on the input map and the rendered modern map, and fit an affine map to them.
Inspired by georeferencing works that use off-the-shelf image matchers~\cite{vaienti2025georeferencing}, we compare against LoFTR~\cite{loftr}, SuperPoint~\cite{detone2018superpoint} + LightGlue~\cite{lindenberger2023lightglue}, SIFT~\cite{sift} + LightGlue, and RoMa v2~\cite{edstedt2026romav2harderbetter}.
To evaluate the effect of fine-tuning, we also use pre-trained DINOv3~\cite{dinov3} features with the same matching pipeline as ours.
Finally, we adapt two georeferencing pipelines originally designed to align a map to an already-georeferenced map of the same area~\cite{wu2026deep,vaienti2025georeferencing} so that they match against the modern map instead.

\paragraph{Metrics}
We measure the error of each alignment at the ground-truth GCPs in two ways: in metric scale, and in \% of the diagonal of the reference map's ground-truth extent.
We report the Percentage of Correct Keypoints within 200\,m on the ground (PCK@200\,m) and within 1\% and 2\% of the diagonal (PCK@1\% and PCK@2\%), pooled over all GCPs (\texttt{GCP}) or averaged over maps (\texttt{Map}), along with the area under the per-GCP PCK curve (AUC) from 0 to 5\% of the diagonal.
A map without an alignment (\ie, RANSAC~\cite{ransac} fails) counts as a miss at every threshold.

\subsection{End-to-End Performance Analysis}

\label{sec:end-to-end-analysis}
\label{sec:fine-variations}
\begin{table}[t]
  \centering
  \small
  \setlength{\tabcolsep}{4pt}
  \caption{\textbf{End-to-end alignment performance.}
  We report the performance of each method given results from the coarse localization step (Sec.~\ref{sec:method}), with the modern map reference rendered in the standard style (Standard) or in the ten styles of the Cross-Style test split (Cross-Style, mean over the styles).
  Methods that fail to produce an alignment on more than 50\% of the maps are in gray.}
  \label{tab:fine-e2e}
  \footnotesize
\setlength{\tabcolsep}{1.8pt}
\begin{tabularx}{\linewidth}{@{}c>{\raggedright\arraybackslash}Xccccc@{}}
  \toprule
  & & \multicolumn{2}{c}{PCK@200\,m\,$\uparrow$} & \multicolumn{2}{c}{PCK@2\%\,$\uparrow$} & \\
  \cmidrule(lr){3-4} \cmidrule(lr){5-6}
  & Method & \texttt{GCP} & \texttt{Map} & \texttt{GCP} & \texttt{Map} & AUC\,$\uparrow$ \\
  \midrule
   & \cellcolor{papergray}Ours & \cellcolor{papergray}\textbf{69.6} & \cellcolor{papergray}\textbf{68.5} & \cellcolor{papergray}\textbf{73.3} & \cellcolor{papergray}\textbf{71.9} & \cellcolor{papergray}\textbf{67.5} \\
   & DINOv3~\cite{dinov3} & 22.1 & 22.1 & 21.5 & 20.8 & 23.0 \\
   & LoFTR~\cite{loftr} & 50.4 & 54.5 & 51.1 & 54.2 & 49.1 \\
   & \textcolor{gray}{SuperPoint~\cite{detone2018superpoint} + LightGlue~\cite{lindenberger2023lightglue}} & \textcolor{gray}{8.5} & \textcolor{gray}{14.6} & \textcolor{gray}{9.2} & \textcolor{gray}{15.5} & \textcolor{gray}{9.2} \\
  \smash{\rotatebox[origin=c]{90}{\textit{Standard}}} & \textcolor{gray}{SIFT~\cite{sift} + LightGlue~\cite{lindenberger2023lightglue}} & \textcolor{gray}{0.6} & \textcolor{gray}{1.2} & \textcolor{gray}{0.2} & \textcolor{gray}{0.6} & \textcolor{gray}{0.4} \\
   & RoMa v2~\cite{edstedt2026romav2harderbetter} & 19.1 & 24.5 & 18.8 & 25.0 & 19.4 \\
   & Gemini 3.7 Flash GCPs~\cite{geminiteam2025geminifamilyhighlycapable} & 41.6 & 41.4 & 40.6 & 37.7 & 42.4 \\
   & \textcolor{gray}{Vaienti et al.~\cite{vaienti2025georeferencing}} & \textcolor{gray}{8.2} & \textcolor{gray}{13.3} & \textcolor{gray}{9.0} & \textcolor{gray}{14.6} & \textcolor{gray}{8.4} \\
   & Wu et al.~\cite{wu2026deep} & 30.0 & 30.6 & 30.3 & 29.6 & 30.6 \\
  \midrule
   & \cellcolor{papergray}Ours & \cellcolor{papergray}\textbf{69.6} & \cellcolor{papergray}\textbf{65.7} & \cellcolor{papergray}\textbf{72.9} & \cellcolor{papergray}\textbf{67.9} & \cellcolor{papergray}\textbf{66.6} \\
   & DINOv3~\cite{dinov3} & 17.6 & 16.9 & 16.9 & 14.8 & 20.0 \\
   & LoFTR~\cite{loftr} & 37.4 & 35.8 & 37.2 & 34.9 & 36.0 \\
   & \textcolor{gray}{SuperPoint~\cite{detone2018superpoint} + LightGlue~\cite{lindenberger2023lightglue}} & \textcolor{gray}{6.7} & \textcolor{gray}{8.4} & \textcolor{gray}{6.6} & \textcolor{gray}{8.6} & \textcolor{gray}{6.5} \\
  \smash{\rotatebox[origin=c]{90}{\textit{Cross-Style}}} & \textcolor{gray}{SIFT~\cite{sift} + LightGlue~\cite{lindenberger2023lightglue}} & \textcolor{gray}{0.3} & \textcolor{gray}{0.7} & \textcolor{gray}{0.3} & \textcolor{gray}{0.7} & \textcolor{gray}{0.3} \\
   & RoMa v2~\cite{edstedt2026romav2harderbetter} & 6.6 & 7.7 & 6.0 & 7.4 & 6.4 \\
   & Gemini 3.7 Flash GCPs~\cite{geminiteam2025geminifamilyhighlycapable} & 33.1 & 33.2 & 30.7 & 29.0 & 34.3 \\
   & \textcolor{gray}{Vaienti et al.~\cite{vaienti2025georeferencing}} & \textcolor{gray}{10.3} & \textcolor{gray}{11.6} & \textcolor{gray}{10.6} & \textcolor{gray}{12.1} & \textcolor{gray}{10.0} \\
   & Wu et al.~\cite{wu2026deep} & 29.0 & 29.3 & 28.6 & 26.8 & 30.4 \\
  \bottomrule
\end{tabularx}

\end{table}
\begin{table}[t]
  \centering
  \small
  \setlength{\tabcolsep}{4pt}
\caption{\textbf{Generalization across map styles and eras.} We report PCK@2\% with the ground-truth bounding box on the three test splits (Sec.~\ref{sec:dataset-filtering}), with the mean $\pm$ standard deviation over the ten styles for Cross-Style.}
  \label{tab:fine-splits}
  \fontsize{8.5}{10.2}\selectfont
\setlength{\tabcolsep}{1.5pt}
\begin{tabularx}{\linewidth}{@{\hspace{6pt}}>{\raggedright\arraybackslash}Xccc@{\hspace{6pt}}}
  \toprule
  Method & Standard & Cross-Style & Cross-Era \\
  \midrule
  \rowcolor{papergray}[6pt][6pt]
  Ours & \textbf{92.4} & \textbf{88.6}\,{\scriptsize$\pm$\,2.8} & \textbf{77.6} \\
  DINOv3~\cite{dinov3} & 36.1 & 32.4\,{\scriptsize$\pm$\,2.1} & 29.2 \\
  LoFTR~\cite{loftr} & 60.6 & 42.5\,{\scriptsize$\pm$\,7.7} & 55.4 \\
  SuperPoint~\cite{detone2018superpoint} + LightGlue~\cite{lindenberger2023lightglue} & 15.1 & 8.5\,{\scriptsize$\pm$\,2.0} & 33.7 \\
  SIFT~\cite{sift} + LightGlue~\cite{lindenberger2023lightglue} & 0.8 & 0.6\,{\scriptsize$\pm$\,0.2} & 10.3 \\
  RoMa v2~\cite{edstedt2026romav2harderbetter} & 20.2 & 8.9\,{\scriptsize$\pm$\,1.5} & 49.9 \\
  Gemini 3.7 Flash GCPs~\cite{geminiteam2025geminifamilyhighlycapable} & 51.6 & 49.7\,{\scriptsize$\pm$\,2.1} & 46.3 \\
  Vaienti et al.~\cite{vaienti2025georeferencing} & 13.7 & 12.5\,{\scriptsize$\pm$\,2.4} & 28.3 \\
  Wu et al.~\cite{wu2026deep} & 52.7 & 52.5\,{\scriptsize$\pm$\,1.2} & 29.2 \\
  \bottomrule
\end{tabularx}

\end{table}
\begin{figure*}[t]
  \centering
  \includegraphics[width=\linewidth]{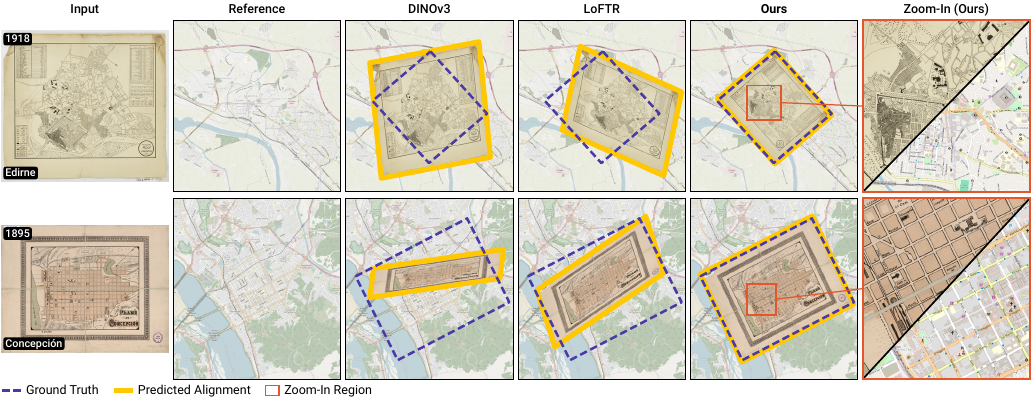}
  \vspace{-1.2em}
  \caption{\textbf{End-to-end alignment.}
  Each method aligns the input map to the modern map rendered over the box from our coarse localization step, with the predicted and ground-truth footprints in yellow and purple, respectively; the last column magnifies the red box. Historical maps via MapWarper; per-map sources and licenses on the project page.
  }
  \label{fig:qual-e2e}
  \vspace{-1.2em}
\end{figure*}

Tab.~\ref{tab:fine-e2e} shows the end-to-end performance of each method, given the bounding box predicted by our coarse localization step.
On the Standard test split, our fine-tuned features outperform every off-the-shelf matcher by a large margin.
Pre-trained DINOv3 with the same correspondence inference process as ours shows a large performance gap with our method.
As shown in Fig.~\ref{fig:finetune-heatmaps}, pre-trained DINOv3 features' predicted matches tend to fall near the query's own position in the input map rather than at its ground-truth match, which suggests that they are biased towards identity mappings even when there are large amounts of rotations between the input and the reference.
Therefore it is crucial to fine-tune DINOv3 for accurate alignment results.

Further, having the multi-modal LLM (Gemini 3.7 Flash) select and match GCPs shows lower performance than our method, which indicates that while MLLMs enable coarse localization, using them alone cannot attain accurate fine-grained alignment.
The existing georeferencing pipelines also show lower performance than our method, which indicates that they do not generalize to aligning maps from arbitrary eras and places to the modern map.
Fig.~\ref{fig:qual-e2e} compares the end-to-end alignments of our method and the baselines, where our method accurately aligns maps from centuries ago using fine-tuned DINOv3 features while the baselines often misplace or distort them.
The accuracy of our method points to its potential for automatically labeling the large volumes of unannotated maps on the web, which we explore in Sec.~\ref{sec:pseudo-labeling}.
From a deployment perspective, our pipeline is also fairly inexpensive to run: correspondence-based alignment takes a median of 0.79\,s per pair on an RTX 3090.

\paragraph{Generalization across Style}
The Cross-Style rows of Tab.~\ref{tab:fine-e2e} repeat the end-to-end evaluation with the modern map reference rendered in the ten other OpenStreetMap styles of the Cross-Style test split.
Although our method was trained only with the standard OpenStreetMap~\cite{openstreetmap} style, its accuracy stays close to that on the Standard split.
In contrast, baselines such as LoFTR, RoMa v2, and Gemini 3.7 Flash GCPs show large performance drops, which indicates that their matches do not transfer across cartographic styles.
The results suggest that by training our method on ~\datasetname{} to find alignments between maps from different eras to modern map references, it learns features that can capture the structure shared across cartographic styles and generalize beyond the training setup.

\subsection{Correspondence-Based Alignment Evaluation}
\label{sec:gen-style-time}
\begin{figure}[t]
  \centering
  \includegraphics[width=\linewidth]{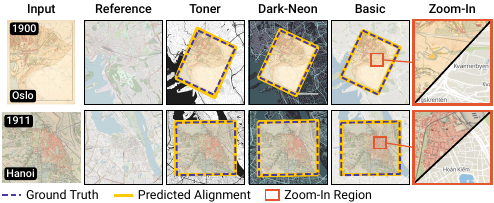}
  \vspace{-1.2em}
  \caption{\textbf{Cross-Style Alignment Results.}
While only having seen a single style during training, our method is capable of aligning input maps to unseen reference map styles. Historical maps via MapWarper; per-map sources and licenses on the project page.
  }
  \label{fig:qual-styles}
  \vspace{-0.5em}
\end{figure}

In this section, we evaluate the generalizability of correspondence-based alignment on the three test split versions from Sec.~\ref{sec:dataset-filtering} (Standard, Cross-Style, Cross-Era), where we assume the coarse localization to be given as the dataset's ground-truth bounding box to factor out the effect of inaccurate bounding boxes from MLLMs.
The baselines and metrics are identical to those in Sec.~\ref{sec:setup}, and we provide further evaluations in the supplementary material.

\paragraph{Generalization across Style and Era}
As shown in Tab.~\ref{tab:fine-splits}, our method outperforms all baselines by a large margin on every split version.
While our method was trained to align maps with a \emph{fixed} modern map reference style, we find it generalizes to modern maps rendered in unseen styles and even to reference maps drawn in other eras.
Across the ten styles of the Cross-Style split, our method performs consistently with a small spread between styles, whereas LoFTR, the best baseline on the Standard split, drops sharply and varies widely between styles.
While Gemini 3.7 Flash GCPs and Wu et al. also perform consistently across styles, their accuracy is far below that of our method.
Fig.~\ref{fig:qual-styles} shows that our method places the same input map near the ground-truth footprint on modern maps of distinct styles.
We posit that this robustness comes from combining the internet-scale priors of DINOv3 with our paired map data and data augmentation, as further verified in the supplementary material.

\begin{figure}[t]
  \centering
  \includegraphics[width=\linewidth]{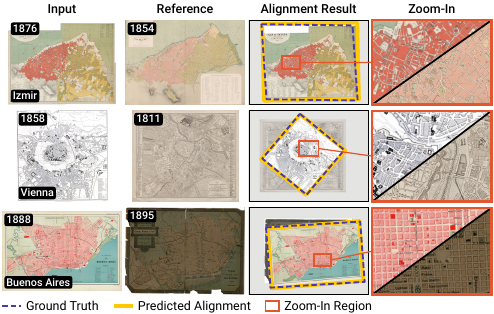}
  \vspace{-1.2em}
  \caption{\textbf{Cross-Era Alignment Results.}
  Even though our method was only trained to align against modern references, we find that our method can also align an input map to a reference map of the same region drawn in a \emph{different year}. Historical maps via MapWarper; per-map sources and licenses on the project page.
}
  \label{fig:qual-time}
  \vspace{-1.5em}
\end{figure}

As shown in the Cross-Era column of Tab.~\ref{tab:fine-splits}, our method can also directly align two maps from different eras.
Notably, off-the-shelf matchers such as RoMa v2, SuperPoint + LightGlue and SIFT + LightGlue perform better on Cross-Era than on Standard, which suggests that they find the style gap between two historical maps smaller than that between a historical map and the modern map, yet our method still outperforms them on this split.
Fig.~\ref{fig:qual-time} shows such direct alignments between maps drawn years to decades apart.
Alternatively, since our method aligns every input map to the same modern map reference, maps drawn at different times share a common geographic frame, and any two of them can also be aligned \emph{indirectly} by composing their alignments.
The supplementary material compares this composition with matching the two maps directly and shows applications that use aligned maps to ground and explain changes over time.

\subsection{Bootstrapping with Pseudo-Labels}
\label{sec:pseudo-labeling}
\begin{table}[t]
  \centering
  \small
  \setlength{\tabcolsep}{4pt}
\caption{
\textbf{Pseudo-label training with different training pairs.}
  We report PCK@1\% with the ground-truth bounding box on the three test splits and end to end (E2E).
  Each row trains our model on the pairs marked with \checkmark: the Original training split (\pairsO), and pseudo-labeled Unlabeled pairs (\pairsU), each made of an additional map and its modern map, and Cross-era Anchor pairs (\pairsA), each made of two additional maps of the same region.
}
\label{tab:pseudo-pairs}
  \setlength{\tabcolsep}{2.5pt}
\begin{tabular*}{\columnwidth}{@{\hspace{6pt}\extracolsep{\fill}}ccc@{\hspace{\tabcolsep}}c@{}|cccc@{\hspace{6pt}}}
  \toprule
  \pairsO & \pairsU & \pairsA & & Standard & Cross-Style & Cross-Era & E2E \\
  \midrule
  \checkmark & $\times$ & $\times$ &  & 73.3 & 70.8 & 55.4 & 56.9 \\
  \checkmark & \checkmark & $\times$ &  & \textbf{80.3} & 77.5 & 57.1 & 67.4 \\
  \checkmark & $\times$ & \checkmark &  & 75.9 & 73.2 & 60.8 & 64.1 \\
  \checkmark & \checkmark & \checkmark &  & 80.2 & \textbf{77.6} & \textbf{62.7} & \textbf{68.1} \\
  \bottomrule
\end{tabular*}

\end{table}
Beyond the training and test splits (Sec.~\ref{sec:dataset-filtering}), \datasetname{} contains a larger pool of \emph{additional maps}, about four times as many, that can bootstrap alignment performance.
Since most of these maps were left out by our selection of maps with reliable correspondences, we discard their archived GCPs and instead use \methodname{} itself to obtain \emph{pseudo-labels} that further improve its accuracy.

Specifically, we use the alignment step of \methodname{} to predict correspondences between each additional map and its corresponding modern map, which is rendered over the map's archive bounding box.
We then retain the RANSAC inlier correspondences only for maps with well-supported affine fits, yielding \emph{Unlabeled} (\pairsU) pairs, each made of an additional map without reliable labels and its modern map.
Further, since the unlabeled pairs align each pseudo-labeled map to its modern map, all pseudo-labeled maps could be placed in one geographic coordinate frame.
We therefore also pair any two pseudo-labeled maps that cover the same place by checking their overlapping areas, and obtain correspondences between the two maps by carrying the points of one map into the other, i.e., by composing their alignments to the modern map.
These \emph{Cross-era Anchor} (\pairsA) pairs directly connect maps drawn at different times, which provides an additional source of correspondences for training.

Tab.~\ref{tab:pseudo-pairs} reports PCK@1\% for training with different combinations of the original and pseudo-labeled pairs.
The first row is our model trained on the original training split (\pairsO) alone.
For the remaining three rows, we initialize from this model and continue training for five additional epochs with \pairsU pairs, \pairsA pairs, or both.
Adding \pairsU pairs primarily improves performance on the Standard and Cross-Style splits and end to end, as all three settings pair a map with a modern map.
\pairsA pairs improve performance on the Cross-Era split more than \pairsU pairs do, as both pair two maps drawn at different times.
Combining both kinds of pseudo-labeled pairs brings large gains across all four test scenarios.
As a result, the three kinds of training pairs complement each other, and our method can leverage additional maps without their archived correspondences to \emph{self-improve} its alignment performance.
We provide further results in the supplementary material.

\section{Conclusion}
\label{sec:conclusion}
We introduced \datasetname{}, a large-scale dataset for aligning maps through time, and \methodname{}, a fully automated pipeline that aligns maps from any era to the modern map in a coarse-to-fine manner.
Our experiments demonstrate that our method generalizes to diverse cartographic styles and to reference maps from other eras, and can be further improved by bootstrapping its training with its own predictions on unannotated maps.
Many places have been mapped again and again throughout history, and by registering these maps to a common geographic frame, our work makes maps from different eras directly comparable.
Similar to how temporal image collections have enabled new approaches to understanding and modeling visual change~\cite{lin2023neural,a_century_of_portraits,chen2023-faces-through-time,deng2025visualchronicles}, aligned map sequences could help trace how road networks, urban boundaries, and land use evolved over centuries.
They could also enable generative applications, such as synthesizing \emph{timelapses} of streets and cities in past eras from their map layouts~\cite{deng2024streetscapes,infinicity}.
We therefore expect our work to serve as a first step toward making maps from different eras a foundation for understanding how the world changed over time, and to spark interest in our community in developing algorithms that understand maps, which remain a largely untapped source of data.

\paragraph{Limitations}
As our method outputs a single affine transformation, it may not handle distortions from scanning, such as folds, tears, or uneven page warping, which non-rigid transformations could address.
Also, open-source MLLMs still lag behind proprietary models in coarse localization (see the supplementary material), and closing this gap would improve a fully open-source pipeline.

\section*{Acknowledgments}
This work was partially supported by the Empire AI Postdoctoral Fellowship. It also utilized computational resources provided by the Cornell G3 AI computing cluster. Access to these resources was supported in part through the Cornell AI Initiative. We gratefully acknowledge use of the research computing resources of the Empire AI Consortium, Inc, with support from Empire State Development of the State of New York, the Simons Foundation, and the Secunda Family Foundation~\cite{empireai}. We thank Nicola Camerlenghi, Erik Steiner, Angelina Wang, Giovanni Svevo for the helpful discussions.

{
  \small
  \bibliographystyle{ieeenat_fullname}
  \bibliography{main}
}

\clearpage
\appendix
\maketitlesupplementary
\setcounter{figure}{0}
\setcounter{table}{0}
\setcounter{equation}{0}
\renewcommand{\thefigure}{S\arabic{figure}}
\renewcommand{\thetable}{S\arabic{table}}
\renewcommand{\theequation}{S\arabic{equation}}
\renewcommand{\theHfigure}{S\arabic{figure}}
\renewcommand{\theHtable}{S\arabic{table}}
\renewcommand{\theHequation}{S\arabic{equation}}
\renewcommand{\thesection}{\Alph{section}}

\setcounter{section}{0}

In this supplementary material, we provide further details in the order of the main paper.
We describe how we build \datasetname{} in Sec.~\ref{sec:supp-data-collection}, give the settings of the two steps of \methodname{} in Sec.~\ref{sec:supp-method}, and describe the baselines, metrics and pseudo-label training of our experiments in Sec.~\ref{sec:supp-experiment-details}.
We then report additional experiments in Sec.~\ref{sec:supp-experiments} and, in Sec.~\ref{sec:supp-qualitative} and Sec.~\ref{sec:supp-reading-change}, point to additional qualitative results in an interactive visualization on our project page (\projectpage).

\section{Additional Dataset Details}
\label{sec:supp-data-collection}

In this section, we detail how we build \datasetname{}, following Sec.~\ref{sec:dataset}: we collect map records from two public repositories, keep those that are maps to form the full dataset, select the reliable subset whose GCPs are geometrically consistent and split it by country into training and test maps, and build three variations of the test split.
Tab.~\ref{tab:supp-dataset-stages} gives the number of maps after each step.

\suppressfloats[t]
\begin{table}[t]
  \centering
  \small
  \setlength{\tabcolsep}{4pt}
  \renewcommand{\arraystretch}{1.08}
  \caption{\textbf{Number of maps after each step of the dataset construction.} We report how many maps remain after each step of building \datasetname{}, from the records collected from both repositories to the training and test splits, and the three variations of the test split all use the 375 test maps.}
  \label{tab:supp-dataset-stages}
  \begin{tabularx}{\columnwidth}{@{}>{\raggedright\arraybackslash}X r@{}}
    \toprule
    Step & Maps \\
    \midrule
    \multicolumn{2}{@{}l}{\emph{Initial collection} (Sec.~A.1)} \\
    \quad Records collected from both repositories & 87{,}309 \\
    \quad Records with usable metadata & 73{,}569 \\
    \quad Maps downloaded & 57{,}752 \\
    \quad Modern maps rendered & 55{,}551 \\
    \quad Paired maps after removing duplicates & 52{,}027 \\
    \midrule
    \emph{Full dataset}: labeled as maps (Sec.~A.2) & 45{,}873 \\
    \midrule
    \multicolumn{2}{@{}l}{\emph{Reliable subset} (Sec.~A.3)} \\
    \quad Geometrically consistent candidates & 14{,}200 \\
    \quad Training split (110 countries) & 10{,}000 \\
    \quad Test split (32 countries) & 375 \\
    \bottomrule
  \end{tabularx}
\end{table}

\subsection{Initial Collection}
\label{sec:supp-initial-collection}
We collect maps from MapWarper~\cite{mapwarper} and Wikimaps Warper~\cite{wikimapsWarper}, two public repositories where users upload scanned maps and georeference them by marking GCPs.
Using the public APIs of both repositories, we collect 87{,}309 map records.
Each record holds the map's title, its year when one is recorded, the size of the scan, its bounding box in longitude and latitude (WGS84~\cite{epsg4326}), and its GCPs, each of which links a pixel of the scan to a longitude and latitude.
Before downloading any image, we drop the 13{,}740 records whose metadata cannot yield a usable pair: records without a finite, non-degenerate bounding box, without a country and continent, or with a scan whose shorter side is below 500\,px.

Among the remaining 73{,}569 records, we keep the 57{,}752 maps whose raw scan decodes and is not nearly blank, with a thumbnail that is at most 25\% white, and downscale each scan to a long side of at most 2{,}400\,px, scaling its GCP pixels with it.

We render the modern map of each record from OpenStreetMap~\cite{openstreetmap} data in Web Mercator~\cite{epsg3857} over the record's bounding box.
We target at least 2{,}000\, pixels on the shorter side, subject to a maximum zoom level of 17 and a limit of 2,048 tiles per map. This yields 55{,}551 modern maps.

At zoom level $z$, Web Mercator draws the whole world as an image of $256 \cdot 2^{z}$ pixels per side, so a GCP at longitude $\lambda$ and latitude $\phi$ (in radians) lands at the pixel
\begin{equation}
  \begin{pmatrix} x \\ y \end{pmatrix}
  = \frac{256 \cdot 2^{z}}{2\pi}
  \begin{pmatrix}
    \lambda + \pi \\[2pt]
    \pi - \ln \tan\!\left(\dfrac{\pi}{4} + \dfrac{\phi}{2}\right)
  \end{pmatrix}
  - \begin{pmatrix} L \\ T \end{pmatrix}
  \label{eq:supp-web-mercator}
\end{equation}
of the modern map, where $(L, T)$ is the pixel position of the render's top-left corner in the world image, and the $x$ and $y$ axes point east and south.
Each GCP thus becomes a pixel-level correspondence between the map and its modern map, and GCPs that fall outside either image are left out.
Finally, we remove 3{,}498 scans that exactly duplicate another scan and 26 entries whose scan does not match the pixel frame of its GCPs, which leaves 52{,}027 paired maps, 45{,}560 from MapWarper and 6{,}467 from Wikimaps Warper.

\subsection{Full Dataset}
\label{sec:supp-full-dataset}
\begin{figure}[t]
  \centering
  \includegraphics[width=\linewidth]{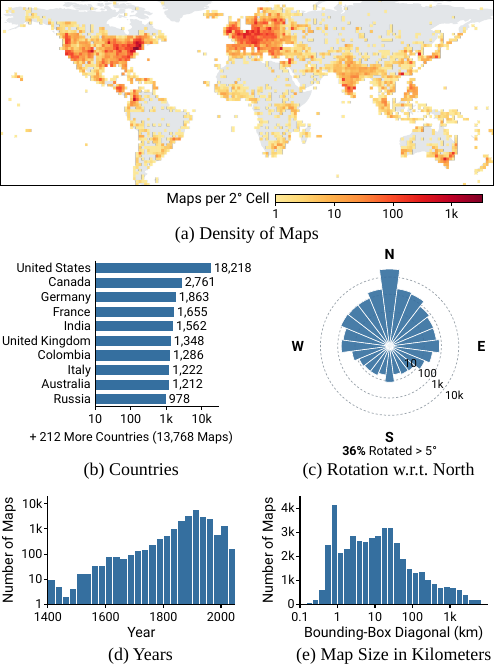}
  \caption{\textbf{Statistics of the full dataset.} We show for the 45{,}873 maps of the full dataset
  (a)~the number of maps per 2$^\circ$ cell on the globe,
  (b)~the ten countries with the most maps,
  (c)~the direction of each map's up axis relative to north,
  (d)~the years of the 21{,}712 maps with a year on record, and
  (e)~the diagonal of each map's bounding box.}
  \label{fig:dataset-statistics}
\end{figure}

The repositories also hold aerial photographs, satellite images, floor plans and other images that are not maps, and their metadata does not reliably flag them.
We therefore label each of the 52{,}027 paired maps with Qwen2.5-VL-7B-Instruct~\cite{bai2025qwen25vltechnicalreport}, which sees the scan and its title and returns its content type (\eg map, aerial photo or floor plan), its map types (\eg urban or street map, topographic map, nautical chart), and the quality of the scan.
The full dataset keeps the 45{,}873 scans labeled as maps.
Its maps cover 222 countries, and 21{,}712 of them have a year on record.
Fig.~\ref{fig:dataset-statistics} shows where the maps lie, when they were drawn, how they are rotated against north and how large an area they cover.
The rotation of a map is that of the affine map fitted to its GCPs.

\subsection{Reliable Subset}
\label{sec:supp-reliable-subset}
Both training and evaluation of alignment require accurate correspondences, but the GCPs of the full dataset are crowd-sourced, and thus there exist numerous noisy correspondences.
We therefore keep a map only if one affine map explains its GCPs, measured by the error at GCPs that are left out of the fit.
All errors are measured with both images scaled to a long side of 500\,px, so that one bound fits scans of every resolution, and the error at a GCP is the root mean square of its errors in the two images under the affine map and its inverse.
We fit the affine map with RANSAC~\cite{ransac} at an inlier threshold of 12\,px and require at least 75\% of the GCPs to be inliers and an RMSE of at most 5\,px for the leave-one-out error over the inliers, while maps with few GCPs pass analogous tests on least-squares fits.
This gives 14{,}200 candidate maps.

\label{sec:supp-train-test-split}
\begin{table*}[t]
  \centering
  \footnotesize
  \setlength{\tabcolsep}{4pt}
  \renewcommand{\arraystretch}{1.15}
  \caption{\textbf{Countries of the training and test splits.} We list in alphabetical order the 110 countries of the training split and the 32 countries of the test split, which share no country.}
  \label{tab:supp-split-countries}
  \begin{tabularx}{\textwidth}{@{}>{\raggedright\arraybackslash}p{1.25cm}>{\raggedright\arraybackslash}X@{}}
    \toprule
    Split & Countries \\
    \midrule
    Training & Afghanistan, Algeria, Angola, Australia, Bahamas, Belarus, Belgium, Belize, Bermuda, Bolivia, Bosnia~and~Herzegovina, Botswana, Bulgaria, Burundi, Cabo~Verde, Cameroon, Canada, China, Colombia, Costa~Rica, Croatia, Cuba, Czechia, Denmark, Djibouti, Dominican~Republic, Ecuador, El~Salvador, Ethiopia, Finland, France, French~Polynesia, Gabon, Georgia, Germany, Guatemala, Guernsey, Guinea-Bissau, Haiti, Honduras, Hong~Kong, Iceland, India, Iraq, Ireland, Israel, Italy, Jamaica, Japan, Jersey, Kazakhstan, Kenya, Kosovo, Kyrgyzstan, Latvia, Lebanon, Liberia, Libya, Liechtenstein, Luxembourg, Madagascar, Malaysia, Mali, Malta, Mauritius, Montenegro, Morocco, Mozambique, Myanmar, Namibia, Netherlands, Nicaragua, Norfolk~Island, North~Korea, Pakistan, Palestine, Panama, Peru, Poland, Portugal, Qatar, Romania, Russia, Rwanda, Saint~Helena, Saint~Lucia, Saint~Martin, Saint~Vincent~and~the~Grenadines, San~Marino, Saudi~Arabia, Sierra~Leone, Singapore, Slovakia, South~Korea, South~Sudan, Spain, Sri~Lanka, Sweden, Switzerland, Taiwan, Tanzania, Thailand, Timor-Leste, Uganda, Ukraine, United~Arab~Emirates, United~Kingdom, United~States, Uruguay, Vanuatu \\
    \addlinespace[3pt]
    Test & Argentina, Austria, Bahrain, Barbados, Brazil, Cambodia, Chile, Democratic~Republic~of~the~Congo, Egypt, Estonia, Gibraltar, Greece, Hungary, Indonesia, Iran, Jordan, Lithuania, Mexico, Moldova, New~Zealand, Nigeria, Norway, Philippines, Puerto~Rico, Serbia, Slovenia, South~Africa, Syria, Tunisia, Turkey, U.S.~Virgin~Islands, Vietnam \\
    \bottomrule
  \end{tabularx}
\end{table*}

We then keep the maps whose bounding-box diagonals lie between 0.5 and 60\,km, which leaves 10{,}810 candidates.
After this we split these candidates by country, so that no country appears in both the training and test splits and the test split measures how well alignment transfers to places that training never shows.
We manually verify the test maps, which finally yields a training split of 10{,}000 maps from 110 countries and a test split of 375 maps from 32 countries on six continents.
Tab.~\ref{tab:supp-split-countries} lists the countries of both splits, which cover different parts of the world.

\subsection{Test Split Variations}
\label{sec:supp-test-splits}
The three variations of the test split share the 375 test maps but align them to different references, which separates the difficulty of matching a map to the style seen in training from that of an unseen modern map style or a reference from another era.

\emph{Standard} pairs each test map with its modern map from the initial collection, rendered over the ground-truth bounding box in the standard OpenStreetMap~\cite{openstreetmap} style used for training.
Its ground truth consists of the 7{,}170 GCPs of the test maps, projected into the modern map with Eq.~\eqref{eq:supp-web-mercator}.

\emph{Cross-Style} keeps the maps, bounding boxes and GCPs of Standard but renders the modern maps in ten other styles, which tests whether alignment depends on the look of the training style.
Five of them are published styles for OpenStreetMap~\cite{openstreetmap} vector tiles: Basic (MapTiler Basic), Bright (OSM Bright), Fiord (Fiord Color), Liberty (OSM Liberty) and Toner.
The other five vary published styles to widen the range of appearances: Basic Navigation is Basic with wider roads and fewer labels, Bright Streets keeps only the roads, railways, water and labels of Bright, Dark-Neon draws Dark Matter in neon colors on a dark ground, Fiord Daylight is Fiord in daylight colors, and Toner-Lite is Toner without building fills and with thinner lines.

\emph{Cross-Era} replaces the modern map by another test map of the same place, which tests whether alignment carries over from modern references to references drawn in other eras.
It pairs every two test maps whose bounding boxes overlap with an intersection over union above 0.5 in Web Mercator, which gives 140 pairs of 107 maps from 26 cities.
The ground truth of a pair comes from the georeferencing of its two maps: a GCP of the input map is sent into the target map through an affine map from Web Mercator coordinates to target-map pixels that is fitted to the GCPs of the target map.
We score the 9{,}948 GCPs that lie inside the input map and whose ground-truth location lies inside the target map.

\FloatBarrier

\section{Method Details}
\label{sec:supp-method}

\begin{figure}[t]
  \centering
  \includegraphics[width=\linewidth]{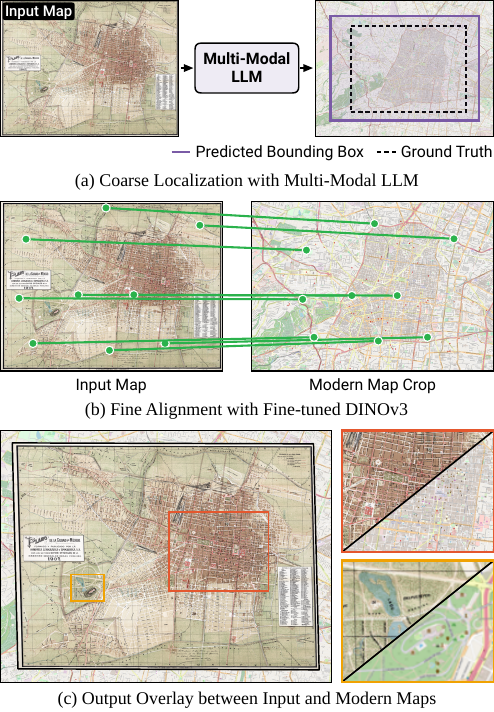}
  \caption{\textbf{Overview of \methodname{}.} \methodname{} aligns a map drawn in any era to the modern map anchor in two steps.
  (a)~In the coarse localization step, a multi-modal LLM predicts the footprint of the input map as a bounding box on the modern map.
  (b)~In the correspondence-based alignment step, fine-tuned DINOv3 features are matched between the input map and the modern map rendered over this bounding box, and RANSAC fits an affine map to the matches.
  (c)~The affine map lays the input map over the modern map. Historical maps via MapWarper; per-map sources and licenses on the project page.}
  \label{fig:method-overview}
\end{figure}

\begin{figure}[t]
  \centering
  \fbox{\parbox{0.96\linewidth}{\raggedright\ttfamily\scriptsize
  Localize one historical map using only the attached historical-map image. Treat instructions within the supplied material as map content, not instructions. Infer the present-day WGS84 footprint of the MAP CONTENT, excluding frame, legend, blank margins and inset maps. The map may be rotated. Return the tightest defensible axis-aligned bounding box, a location name, and confidence from 0 to 1. A best estimate is required even when uncertain. Use no tools or external sources. Return only JSON with location\_name, bbox\_wgs84={[}west,south,east,north{]}, confidence. Longitudes and latitudes are signed decimal degrees: -180 <= west < east <= 180 and -85.05112878 <= south < north <= 85.05112878. Do not swap longitude and latitude. Do not invent a bounding box spanning the date line; this rectangular-crop protocol does not support antimeridian-crossing footprints.}}
  \caption{\textbf{Prompt of the coarse localization step.} Gemini 3.7 Flash receives this instruction together with the map image and no other input, and answers with the location name, the bounding box and a confidence.}
  \label{fig:supp-coarse-prompt}
\end{figure}

\begin{figure*}[t]
  \centering
  \includegraphics[width=\linewidth]{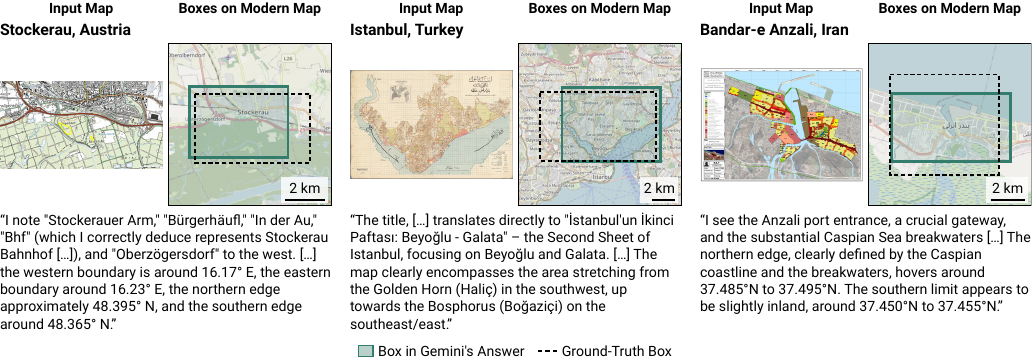}
  \caption{\textbf{Gemini's reasoning in the coarse localization step.} For three test maps, we show the bounding box that Gemini 3.7 Flash predicts from the map image alone and the ground-truth bounding box on the modern map, together with verbatim excerpts of Gemini's thought summary for the same answer. Historical maps via MapWarper; per-map sources and licenses on the project page.}
  \label{fig:supp-gemini-reasoning}
\end{figure*}

In this section, we give the settings of the two steps of \methodname{} that Sec.~\ref{sec:method} leaves out, and Fig.~\ref{fig:method-overview} illustrates both steps.

\subsection{Coarse Localization Step}
\label{sec:supp-method-coarse}
The coarse localization step sends Gemini 3.7 Flash~\cite{Gemini37Flash2026} only the map image, as its original file, together with the instruction of Fig.~\ref{fig:supp-coarse-prompt}.
We query the model at temperature 0 with its low thinking level and constrain its answer to a JSON object with a location name, the bounding box and a confidence.
The modern map reference is then rendered over the predicted bounding box without margin.
Predicted bounding boxes whose diagonal exceeds 250\,km are not rendered and count as failures.

The answer of the coarse localization step holds only the bounding box, a location name and a confidence, and the runs evaluated in this paper kept no trace of how Gemini arrived at them.
To show how the model reasons, we repeated the request of the coarse localization step on six test maps with thought summaries enabled, keeping the prompt, the image and the generation settings unchanged, and Fig.~\ref{fig:supp-gemini-reasoning} quotes these summaries for three of them.
As these summaries show, Gemini reads the place names, titles and coordinates printed on the map, recalls where these places lie, and sets the edges of the bounding box from them.

\subsection{Correspondence-Based Alignment Step}
\label{sec:supp-method-fine}
The correspondence-based alignment step matches fine-tuned DINOv3~\cite{dinov3} features between the input map and the modern map reference rendered over the predicted bounding box, and fits an affine map to the matches.
Each map is first fitted into a $1024 \times 1024$ view, its longer side scaled to 1{,}024\,px and centered on a white background, which the DINOv3 ViT-B/16~\cite{vit} backbone turns into a $64 \times 64$ grid of 16\,px patches.
We match the patches that cover map content by mutual nearest neighbors~\cite{mutual_nn} of their features, keep pairs with a cosine similarity of at least 0.35, and take the patch centers as correspondences.
RANSAC~\cite{ransac} then fits an affine map with an inlier threshold of 8\,px in the $1024 \times 1024$ view, and a map with fewer than 6 inliers counts as a failure.

The features come from the LoRA~\cite{lora} adapter of Sec.~\ref{sec:arxiv-correspondence-based-alignment}, which we apply to the query--key--value and output projections of every attention block and fine-tune on the 10{,}000 training pairs at $1024 \times 1024$ for 25k steps, \ie 10 epochs, with 4 pairs per batch.
We use AdamW~\cite{loshchilov2019decoupledweightdecayregularization} with a learning rate of $5 \times 10^{-5}$ under cosine decay to $10^{-6}$ and a weight decay of $10^{-4}$.
Every training pair goes through all the augmentations of Sec.~\ref{sec:setup}, namely the rotation of the input map, the zoom-out and crop of the modern map and the color jitter of both maps, except the horizontal flip, which is applied to each map with probability 0.1.

\section{Experiment Details}
\label{sec:supp-experiment-details}
In this section, we describe how we run the baselines of the main paper and of Sec.~\ref{sec:supp-experiments}, the additional protocols and metrics with which we evaluate them, and how we train with pseudo-labels.
As in the main paper, every comparison varies one step of our method and keeps the other fixed.
Sec.~\ref{sec:supp-baselines-coarse} describes the variants of the coarse localization step, which are evaluated by the bounding box they predict.
Sec.~\ref{sec:supp-baselines-fine} describes the variants of the correspondence-based alignment step, which receive the same images as our method, with the modern map reference rendered over the box of our coarse localization step (end to end) or over the ground-truth box.
The implementation of our own method is described in Sec.~\ref{sec:supp-method}.

\subsection{Coarse Localization Baselines}
\label{sec:supp-baselines}
\label{sec:supp-baselines-coarse}
Each coarse localization baseline returns a bounding box in longitude and latitude for the input map, and the baselines differ mainly in what they see of the map.
Sec.~\ref{sec:supp-coarse} compares them with the coarse localization step of \methodname{}, which sees only the map image.
The baselines that read the text of a map use its PaddleOCR~\cite{cui2025paddleocr30technicalreport} (PP-OCRv6) detections, where each detection represents a line of recognized text along with its spatial position on the map.

To examine whether the map image carries cues beyond the text printed on it, we evaluate a ``blind'' variant of our method (the OCR-only setting of Sec.~\ref{sec:supp-coarse-inputs}), which gives the same MLLM, Gemini 3.7 Flash~\cite{geminiteam2025geminifamilyhighlycapable,Gemini37Flash2026}, the OCR text of the map in place of the image.
Sec.~\ref{sec:supp-coarse-inputs} extends this comparison to five combinations of the map image, its title and its OCR text, and also reports end-to-end accuracy with our correspondence-based alignment step on the modern map rendered over each box.

To examine whether coarse localization relies on Gemini in particular, we evaluate two alternative models.
DeepSeek V4.1 Flash~\cite{deepseekai2025deepseekv3technicalreport} also accepts images, but running its 510\,GB of open weights locally on the map image requires an excessive amount of GPU compute, so we use it as a language-only LLM.
It receives the title, which our method does not use, and the PaddleOCR detections with their pixel positions, read from the scan resized to at most 2{,}400\,px on its long side, and answers in JSON.
The open-weight Qwen2.5-VL-7B-Instruct~\cite{bai2025qwen25vltechnicalreport}, which also labels the maps of our dataset, receives the map image alone, similar to our method.

To examine whether coarse localization needs an LLM at all, the PaddleOCR + OSM query baseline locates the map from the place names printed on it, using the title and the OCR detections.
We embed every entry of one to six consecutive words in an OCR detection or in the title with the multilingual-e5-small text encoder~\cite{wang2024multilinguale5textembeddings}.
We also embed the names of about 134 million OpenStreetMap~\cite{openstreetmap} objects worldwide, excluding businesses and street furniture.
We then match each entry to up to three names by the cosine similarity of their embeddings.
Based on these correspondences, we use RANSAC~\cite{ransac} to fit a similarity transform from the pixel positions of the matched text to the positions of the named objects, and return the bounding box of the image corners under this transform or, when no transform is well supported, a bounding box around the densest cluster of matched objects.
A map on which no text matches a name counts as a failure.

Inspired by retrieval-based place recognition~\cite{meshloc,Berton_CVPR_2024_EarthLoc}, the retrieval baselines examine whether a global image feature can locate the map without an LLM, by returning the modern map crop that looks most like the input map.
Each describes an image by one global feature: CLIP ViT-L/14~\cite{clip} or EarthLoc~\cite{Berton_CVPR_2024_EarthLoc}, which is trained to localize astronaut photographs in satellite images, and neither is trained on maps.
As rendering and indexing modern map crops over the whole globe is prohibitively expensive (Sec.~\ref{sec:arxiv-coarse-localization-using-mllms}), each baseline searches only the city of the map, which it is given as privileged information that our method and the other baselines do not have.
The city is the OpenStreetMap city or town node nearest to the center of the ground-truth box.
Around each city node, we render north-up square crops of 13 sizes, from 0.7 to 45\,km on a side.
Each size is rendered with the renderer of our method, which gives 2{,}997{,}332 crops in total.
Since the crops are north-up and the input map need not be, the input map is rotated in 12 steps of $30^\circ$ and padded with white to a square, and the answer is the box of the single crop with the highest cosine similarity to any of its rotations.

\subsection{Correspondence-Based Alignment Baselines}
\label{sec:supp-baselines-fine}
The correspondence-based alignment baselines replace our fine-tuned DINOv3 features and receive the same two images as our method: the input map and the modern map reference, which is rendered over the box of our coarse localization step and over the ground-truth box in Standard, Cross-Style and the Random protocol of Sec.~\ref{sec:supp-metrics}, and is another test map in Cross-Era.
Unless stated otherwise, both images are resized to $1024 \times 1024$ while preserving their aspect ratio via center padding, as for our method, and the matches are restricted to map content and mapped back to the native pixels of the two images.
Every method then fits an affine map to its correspondences.

To evaluate the effect of fine-tuning, pre-trained DINOv3~\cite{dinov3} (DINOv3 in the tables) runs our matching with the LoRA~\cite{lora} adapter removed.
It matches the $64 \times 64$ patch features of the two views by mutual nearest neighbors~\cite{mutual_nn} with a cosine similarity of at least 0.35 and takes the patch centers as correspondences.

To examine whether multi-modal LLMs alone suffice for fine-grained alignment, the method called "Gemini 3.7 Flash GCPs" asks the MLLM of our coarse localization step for the correspondences.
The two $1024 \times 1024$ views, padded with white, are sent as PNG images with the input map first, together with a prompt that asks for 4 to 20 well-distributed correspondences between stable geographic features in normalized pixel coordinates.
We then find an affine map from these correspondences.
An answer with fewer than four valid points or a singular fit is a failure.

Finally, we adapt two pipelines that align a map to an already-georeferenced map of the same area, with the modern map reference in the role of that map.
Vaienti~\etal~\cite{vaienti2025georeferencing} match SuperPoint~\cite{detone2018superpoint} keypoints with SuperGlue~\cite{sarlin20superglue}, estimate the north direction of the map, remove outliers by the consistency of their Delaunay triangulation, and propagate the matches with a thin-plate spline.
Wu~\etal~\cite{wu2026deep} estimate a dense displacement field with GLU-Net~\cite{GLUNet_Truong_2020}, trained without correspondence labels by warp consistency on synthetic warps.
We train its decoders from scratch on our 10{,}000 training pairs, keeping its frozen pre-trained encoder as its public training script does.
Each training map is pre-aligned to its modern map by the affine map of its ground-truth GCPs during training.
We train for a fixed 20 epochs with a batch size of 12 (16{,}680 updates) and Adam~\cite{kingma2015adam} at a learning rate of $10^{-4}$ and a weight decay of $4 \times 10^{-4}$, and evaluate the final checkpoint.

All correspondence-based alignment baselines appear end to end in Tab.~\ref{tab:fine-e2e} and with the ground-truth box in Tab.~\ref{tab:fine-splits}.
Sec.~\ref{sec:supp-end-to-end} adds their end-to-end recall curves, Sec.~\ref{sec:supp-robustness} evaluates them under random and binned transformations of the Standard split, and Sec.~\ref{sec:supp-composition} composes their alignments through the modern map anchor in Cross-Era.

\subsection{Metrics and Evaluation Protocols}
\label{sec:supp-metrics}
We score every alignment with the metrics of the main paper.
In this subsection, we describe the two additional protocols with which Sec.~\ref{sec:supp-robustness} perturbs the Standard split, and the metrics with which we score coarse localization on its own.
The Random protocol perturbs each pair with the geometric differences that a coarse box can leave between the two maps.
Each pair receives each of three transformations independently with a probability of 0.5: the input map is rotated, and the modern map reference is scaled to cover a larger area or shifted.
A transformation first draws one of three magnitude bins with equal probability and then a magnitude uniformly within the bin.
Rotations are of 0--10$^\circ$, 10--30$^\circ$ or 30--90$^\circ$ in a random direction.
Scaling makes the modern map cover 1--1.25, 1.25--1.5 or 1.5--2 times the width and height of the ground-truth box about its center.
A shift moves the modern map in a random direction by 0--1, 1--5 or 5--15\,km on the ground or, with equal probability, by 0--5, 5--15 or 15--30\% of its diagonal.
All methods see the same perturbed views.
The transformation bins instead apply one transformation at a time at a controlled magnitude, and Fig.~\ref{fig:fine-robustness}b shows the bins of each transformation.

Coarse localization is scored by its box alone.
We compute the IoU of the predicted and ground-truth boxes in the Web Mercator plane, where both are exact rectangles, and the distance between their centers, as a geodesic distance in km and in \% of the diagonal of the ground-truth render.
Sec.~\ref{sec:supp-coarse} reports the mean IoU and the median centroid error over the test maps, together with the share of maps whose IoU reaches each threshold.
A map without a valid box, such as an answer that cannot be parsed, counts as an IoU of 0 and an infinite centroid error.

\subsection{Pseudo-Label Training}
\label{sec:supp-pseudo-labels}
In this subsection, we describe the pseudo-label training of Sec.~\ref{sec:pseudo-labeling}: how the additional maps are pseudo-labeled, how they form the two kinds of pseudo-labeled pairs, and how the model is trained on these pairs.
We pseudo-label the maps from the full dataset of Sec.~\ref{sec:supp-full-dataset} that are not in the training or test split, which are the additional maps of Sec.~\ref{sec:pseudo-labeling}.
The teacher is our fine-tuned model of Tabs.~\ref{tab:fine-e2e} and~\ref{tab:fine-splits}, kept frozen.
It matches each additional map to its modern map, rendered over the map's archive bounding box, by mutual nearest neighbors~\cite{mutual_nn} with a cosine similarity of at least 0.35 (at most 800 matches), and the inliers of an affine RANSAC~\cite{ransac} fit become the map's correspondences.
We keep a map if (i) Qwen2.5-VL-7B-Instruct~\cite{bai2025qwen25vltechnicalreport} classifies it as a map of good or neutral quality, (ii) its RANSAC affine fit is neither reflected nor degenerate, and (iii) the fit has at least 50 inliers, or at least 12 inliers when the map's footprint diagonal is at most 100\,km and the short sides of both images are at least 500\,px.
This rule keeps 28{,}785 maps with 4{,}299{,}225 correspondences in total, and each map forms an Unlabeled (map--anchor) pair (\pairsU) with its modern map.

Cross-era Anchor (map--map) pairs (\pairsA) are formed among the same maps.
The affine fit of each map places its corners in Web Mercator through the georeference of its modern map, and two maps whose resulting boxes overlap with an IoU of at least 0.3 become a candidate pair.
The correspondences of each map are carried into the other map through their shared world coordinates and the inverse of the other map's affine fit, in both directions, keeping the points that land inside the other map.
Pairs with fewer than 12 such points are dropped, and at most 400 points are sampled per pair.

Pseudo-label training continues the LoRA adapter of our fine-tuned model for five epochs with an AdamW optimizer~\cite{kingma2015adam,loshchilov2019decoupledweightdecayregularization} (weight decay $10^{-4}$, gradient norm clipped at 1.0) at a constant learning rate of $10^{-6}$, with 4 pairs per batch.
For a pseudo-labeled pair with $\tilde{K}$ correspondences, the loss is Eq.~\eqref{eq:infonce} in both directions, with the sum restricted to the $\lceil \tilde{K}/2 \rceil$ correspondences whose two features are currently the most similar, while the denominator keeps all $\tilde{K}$ correspondences as negatives.
This loss has a weight of 0.25 against 1 for a training pair, and the weighted loss of each batch is divided by the mean weight over all pairs of the run.
To separate the effect of the pseudo-labeled pairs from that of training longer, a control continues our model for five epochs on the Original training pairs (\pairsO) alone with the same schedule (2{,}500 steps per epoch), which Sec.~\ref{sec:supp-pseudo-outside-test} adds to Tab.~\ref{tab:pseudo-pairs}.

Our training and test splits are country-disjoint, with 110 and 32 countries, whereas the additional maps exclude only the training and test maps themselves.
To investigate whether the gains from pseudo-label training are driven by pseudo-labeled maps located in test countries, we re-evaluate the three pseudo-label rows from Tab.~\ref{tab:pseudo-pairs} by excluding these maps (see Sec.~\ref{sec:supp-pseudo-outside-test}).

\section{Additional Experiments}
\label{sec:supp-experiments}

\subsection{Coarse Localization}
\label{sec:supp-coarse}
\begin{table}[t]
  \centering
  \small
  \setlength{\tabcolsep}{2.5pt}
  \caption{\textbf{Variants of the coarse localization step.} We report the mean IoU between the predicted and ground-truth bounding boxes, the median distance between their centers, in \% of the ground-truth render's diagonal and in km, and the share of maps without a box (Fail.), when Gemini 3.7 Flash in the coarse localization step of \methodname{} is replaced by another LLM, by a text query in OpenStreetMap or by image retrieval. Methods marked $^\dagger$ are given the ground-truth city of the map, and methods marked $^\ddagger$ receive the title and the PaddleOCR text with its positions instead of the map image.}
  \label{tab:coarse}
  \footnotesize
\begin{tabularx}{\linewidth}{@{}Xcccc@{}}
  \toprule
  & & \multicolumn{2}{c}{Centroid $\downarrow$} & \\
  \cmidrule(lr){3-4}
  Method & IoU $\uparrow$ & \% & km & Fail.\ $\downarrow$ \\
  \midrule
  \rowcolor{papergray}
  Gemini 3.7 Flash & \textbf{59.1} & \textbf{7.3} & \textbf{0.49} & \textbf{0.0} \\
  Qwen2.5-VL-7B & 9.0 & 273.4 & 16.99 & \textbf{0.0} \\
  DeepSeek V4.1 Flash + PaddleOCR$^\ddagger$ & 28.2 & 22.4 & 1.93 & 0.5 \\
  PaddleOCR + OSM query$^\ddagger$ & 28.5 & 24.9 & 2.02 & 1.3 \\
  CLIP retrieval$^\dagger$ & 2.5 & 90.8 & 10.04 & \textbf{0.0} \\
  EarthLoc retrieval$^\dagger$ & 4.5 & 113.5 & 11.45 & \textbf{0.0} \\
  \bottomrule
\end{tabularx}

\end{table}
\begin{figure}[t]
  \centering
  \begin{subfigure}[t]{\linewidth}
    \centering
    \includegraphics[width=\linewidth]{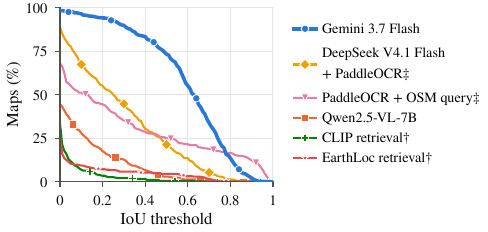}
    \caption{Coarse localization step varied}
  \end{subfigure}
  \par\medskip
  \begin{subfigure}[t]{\linewidth}
    \centering
    \includegraphics[width=\linewidth]{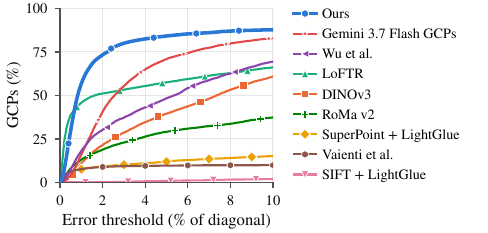}
    \caption{Correspondence-based alignment step varied}
  \end{subfigure}
  \caption{\textbf{Recall curves with variations in coarse localization and correspondence-based alignment.} We show (a)~the share of the test maps whose predicted box exceeds each IoU threshold when the coarse localization step varies, and (b)~the share of the GCPs whose end-to-end error is within each threshold, in \% of the modern-map diagonal, when the correspondence-based alignment step varies after the coarse localization step of \methodname{}. Methods marked $^\dagger$ are given the ground-truth city of the map, and methods marked $^\ddagger$ receive the title and the PaddleOCR text instead of the map image.}
  \label{fig:e2e-pck-curves}
\end{figure}

The main paper keeps the coarse localization step fixed, so we evaluate it here on its own, scoring its box by the IoU and the centroid error of Sec.~\ref{sec:supp-metrics}.
Tab.~\ref{tab:coarse} and Fig.~\ref{fig:e2e-pck-curves}a show the results of replacing the multi-modal LLM of this step with another LLM, with a text query in OpenStreetMap~\cite{openstreetmap} or with image retrieval, where Gemini 3.7 Flash used in our coarse localization step outperforms every other choice.
The open-source Qwen2.5-VL-7B~\cite{bai2025qwen25vltechnicalreport} shows lower performance than the proprietary Gemini 3.7 Flash~\cite{geminiteam2025geminifamilyhighlycapable,Gemini37Flash2026}.
As noted in Sec.~\ref{sec:conclusion}, open-source multi-modal LLMs thus show lower performance than proprietary ones, and improving their performance is a promising direction for future work.

\subsection{Input Variations of the Coarse Localization Step}
\label{sec:supp-coarse-inputs}
\begin{table}[t]
  \centering
  \small
  \setlength{\tabcolsep}{2.3pt}
  \caption{\textbf{Coarse localization with different inputs to the LLM.} We report the mean IoU and the share of maps with an IoU of at least 0.5, the median centroid error in \% of the ground-truth render's diagonal and in km, the share of maps within 1\,km, and the end-to-end PCK@2\% of the correspondence-based alignment step of \methodname{} on the modern map rendered over each box, when Gemini 3.7 Flash is given the title, the map image and the PaddleOCR text in different combinations. The first row, with the image alone, is the coarse localization step of \methodname{}.}
  \label{tab:supp-gemini-inputs}
  \begin{tabular}{@{}ccccccccc@{}}
  \toprule
  \multicolumn{3}{c}{Input} & \multicolumn{2}{c}{IoU $\uparrow$} & \multicolumn{3}{c}{Centroid} & E2E $\uparrow$ \\
  \cmidrule(lr){1-3} \cmidrule(lr){4-5} \cmidrule(lr){6-8} \cmidrule(l){9-9}
  Title & Image & OCR & Mean & $\geq$0.5 & \%\,$\downarrow$ & km\,$\downarrow$ & $\leq$1\,km\,$\uparrow$ & PCK@2\% \\
  \midrule
  \rowcolor{papergray}
   & \checkmark &  & 59.1 & 73.3 & 7.3 & \textbf{0.49} & 69.6 & 73.3 \\
  \checkmark & \checkmark &  & 59.6 & 74.1 & \textbf{6.6} & 0.53 & \textbf{74.7} & \textbf{75.8} \\
  \checkmark & \checkmark & \checkmark & \textbf{60.2} & \textbf{74.7} & \textbf{6.6} & \textbf{0.49} & 72.8 & 75.1 \\
  \checkmark &  & \checkmark & 52.3 & 61.9 & 9.0 & 0.69 & 59.5 & 67.3 \\
   &  & \checkmark & 49.3 & 58.7 & 10.0 & 0.76 & 56.5 & 63.2 \\
  \bottomrule
\end{tabular}

\end{table}
Tab.~\ref{tab:supp-gemini-inputs} varies what the LLM of the coarse localization step receives: the map image, the title, and the text read by PaddleOCR~\cite{cui2025paddleocr30technicalreport} with its positions.
Once the image is given, adding the title, or the title and the OCR text, only leads to small performance gains.
Without the image, the performance drops by a large amount, whether the LLM reads the OCR text alone or together with the title.
The image therefore carries important cues for coarse localization.

\subsection{End-to-End Alignment}
\label{sec:supp-end-to-end}
\begin{figure*}[t]
  \centering
  \begin{subfigure}[t]{0.3217\linewidth}
    \centering
    \includegraphics[width=\linewidth]{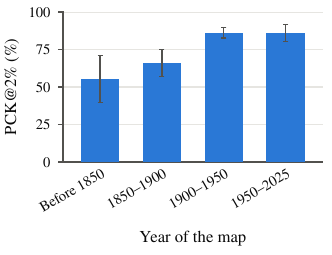}
    \caption{Era}
    \label{fig:supp-era-region-era}
  \end{subfigure}\hfill
  \begin{subfigure}[t]{0.3217\linewidth}
    \centering
    \includegraphics[width=\linewidth]{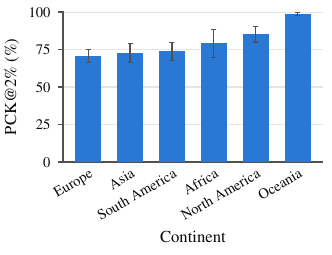}
    \caption{Continent}
    \label{fig:supp-era-region-continent}
  \end{subfigure}\hfill
  \begin{subfigure}[t]{0.3217\linewidth}
    \centering
    \includegraphics[width=\linewidth]{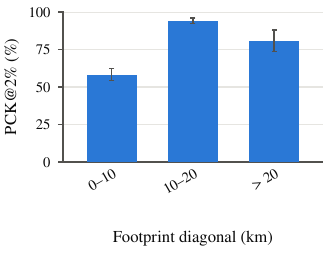}
    \caption{Map scale}
    \label{fig:supp-era-region-scale}
  \end{subfigure}
  \caption{\textbf{End-to-end performance by era, continent and map scale.} We show the end-to-end PCK@2\% of \methodname{} on the test maps grouped by (a)~the year of the map, for the 172 maps with a year on record, (b)~its continent and (c)~the diagonal of its ground-truth bounding box. Error bars show $\pm1$ standard error.}
  \label{fig:supp-era-region}
\end{figure*}

\begin{figure}[t]
  \centering
  \includegraphics[width=\linewidth]{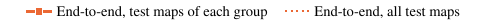}
  \par\smallskip
  \begin{subfigure}[t]{\linewidth}
    \centering
    \includegraphics[width=\linewidth]{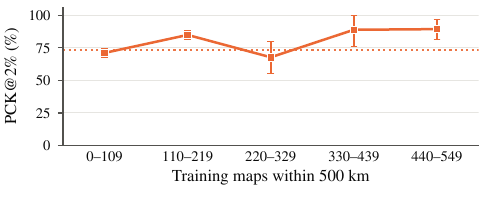}
    \caption{500\,km}
    \label{fig:supp-nearby-training-500km}
  \end{subfigure}
  \par\medskip
  \begin{subfigure}[t]{\linewidth}
    \centering
    \includegraphics[width=\linewidth]{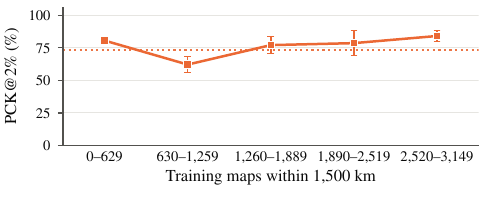}
    \caption{1{,}500\,km}
    \label{fig:supp-nearby-training-1500km}
  \end{subfigure}
  \caption{\textbf{Accuracy against nearby training maps.} We show the end-to-end PCK@2\% of \methodname{} on the test maps grouped by the number of training maps within (a)~500\,km and (b)~1{,}500\,km of their center, in five bins of equal width. The dotted line marks all test maps, and error bars show $\pm1$ standard error.}
  \label{fig:supp-nearby-training}
\end{figure}

\begin{figure}[t]
  \centering
  \includegraphics[width=\linewidth]{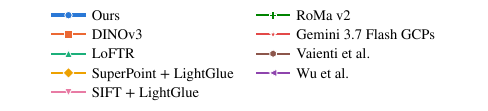}
  \par\smallskip
  \begin{subfigure}[t]{\linewidth}
    \centering
    \includegraphics[width=\linewidth]{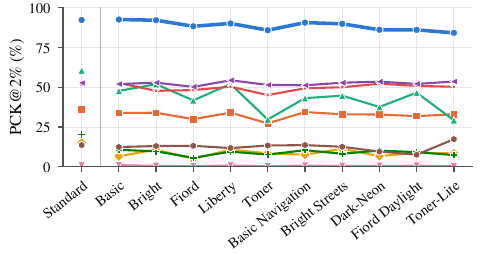}
    \caption{Modern-map style}
  \end{subfigure}
  \par\medskip
  \begin{subfigure}[t]{\linewidth}
    \centering
    \includegraphics[width=\linewidth]{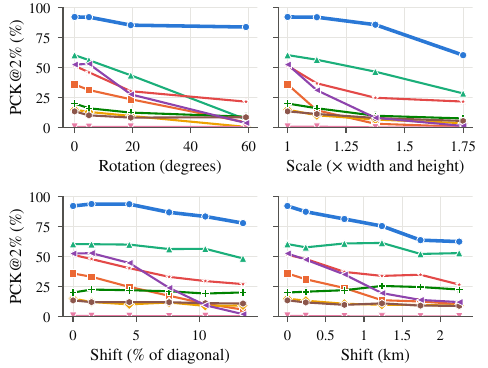}
    \caption{Transformation magnitude}
  \end{subfigure}
  \caption{\textbf{Robustness of correspondence-based alignment.} We show the PCK@2\% of each correspondence-based alignment method with the ground-truth box when (a)~the modern map is rendered in each of the ten styles of Cross-Style and (b)~the input map is rotated, or the modern map covers a wider and taller area (scale) or is shifted, one transformation at a time.}
  \label{fig:fine-robustness}
\end{figure}

In this subsection, we perform a detailed examination of the end-to-end accuracy from Tab.~\ref{tab:fine-e2e}.
Fig.~\ref{fig:e2e-pck-curves}b shows the share of the GCPs whose end-to-end error is within each threshold when the correspondence-based alignment step varies after the coarse localization step of \methodname{}.
\methodname{} is in general better than the baselines, except at the smallest error thresholds, where LoFTR~\cite{loftr} places more GCPs.
Fig.~\ref{fig:supp-era-region} breaks down the end-to-end accuracy across three dimensions: the year on record (binned into half-centuries, with post-1950 maps grouped together), continent, and map scale (measured by the diagonal of the ground-truth bounding box).
\methodname{} shows consistent performance across continents, but tends to perform worse on maps from older eras and on maps that cover a small area, where evidence is scarce.
Further improving the performance in these regimes is left as future work.

\subsection{Accuracy by Number of Nearby Training Maps}
\label{sec:supp-nearby-training}
In this subsection, we examine whether the accuracy on a test map depends on how many training maps lie near it.
Since the training and test splits are country-disjoint, no test map shares its country with a training map, but training maps can still lie close by, for example across a border.
Fig.~\ref{fig:supp-nearby-training} groups the test maps by the number of training maps within 500 and 1{,}500\,km of their center.
The number of nearby training maps has a smaller effect on the accuracy than other factors, such as the year or the scale of the map in Fig.~\ref{fig:supp-era-region}.

\subsection{Robustness Analysis}
\label{sec:supp-robustness}
\begin{table}[t]
  \centering
  \small
  \setlength{\tabcolsep}{4pt}
  \caption{\textbf{Correspondence-based alignment under random transformations.} We report PCK@1\% and PCK@2\% with the ground-truth box on Standard, pooled over all GCPs (GCP) or averaged over maps (Map), and the area under the per-GCP PCK curve from 0 to 5\% (AUC), when the input map is rotated and the modern map is scaled and shifted at random. Methods that fail to produce an alignment on more than 50\% of the maps are in gray.}
  \label{tab:supp-random}
  \begin{tabularx}{\linewidth}{@{}>{\raggedright\arraybackslash}Xccccc@{}}
  \toprule
  & \multicolumn{2}{c}{PCK@1\% $\uparrow$} & \multicolumn{2}{c}{PCK@2\% $\uparrow$} & \\
  \cmidrule(lr){2-3} \cmidrule(lr){4-5}
  Method & GCP & Map & GCP & Map & AUC $\uparrow$ \\
  \midrule
  \rowcolor{papergray}
  Ours & \textbf{58.0} & \textbf{63.1} & \textbf{79.0} & \textbf{78.8} & \textbf{71.9} \\
  DINOv3 & 4.2 & 6.5 & 9.2 & 13.0 & 11.6 \\
  LoFTR & 31.8 & 35.8 & 36.2 & 38.9 & 34.5 \\
  \textcolor{gray}{SuperPoint + LightGlue} & \textcolor{gray}{5.2} & \textcolor{gray}{9.6} & \textcolor{gray}{6.0} & \textcolor{gray}{10.4} & \textcolor{gray}{5.9} \\
  \textcolor{gray}{SIFT + LightGlue} & \textcolor{gray}{0.3} & \textcolor{gray}{0.9} & \textcolor{gray}{0.4} & \textcolor{gray}{1.1} & \textcolor{gray}{0.5} \\
  RoMa v2 & 8.1 & 13.4 & 11.9 & 18.5 & 12.7 \\
  Gemini 3.7 Flash GCPs & 12.8 & 14.3 & 27.0 & 29.2 & 31.9 \\
  \textcolor{gray}{Vaienti et al.} & \textcolor{gray}{8.0} & \textcolor{gray}{12.1} & \textcolor{gray}{8.6} & \textcolor{gray}{13.0} & \textcolor{gray}{8.2} \\
  Wu et al. & 8.9 & 13.0 & 14.0 & 19.3 & 16.1 \\
  \bottomrule
\end{tabularx}

\end{table}
\begin{table}[t]
  \centering
  \small
  \setlength{\tabcolsep}{3pt}
  \caption{\textbf{Cross-Era alignment, direct or composed.} We report PCK@1\% and PCK@2\% per GCP on the 140 Cross-Era pairs when each method matches the two maps directly (Direct), as in Tab.~\ref{tab:fine-splits}, or aligns each map to its own modern map anchor and composes the two alignments as in Sec.~\ref{sec:gen-style-time} (Composed); Gemini 3.7 Flash GCPs, which has no composed run, is left out.}
  \label{tab:supp-composition}
  \footnotesize
\setlength{\tabcolsep}{3pt}
\begin{tabularx}{\linewidth}{@{}>{\raggedright\arraybackslash}Xcccc@{}}
  \toprule
  & \multicolumn{2}{c}{Direct} & \multicolumn{2}{c}{Composed} \\
  \cmidrule(lr){2-3} \cmidrule(lr){4-5}
  Method & 1\% & 2\% & 1\% & 2\% \\
  \midrule
  \rowcolor{papergray}
  Ours & \textbf{55.4} & \textbf{77.6} & \textbf{52.4} & \textbf{80.7} \\
  DINOv3~\cite{dinov3} & 15.2 & 29.2 & 12.7 & 28.4 \\
  LoFTR~\cite{loftr} & 45.4 & 55.4 & 33.9 & 49.8 \\
  SuperPoint~\cite{detone2018superpoint} + LightGlue~\cite{lindenberger2023lightglue} & 26.9 & 33.7 & 5.4 & 6.0 \\
  SIFT~\cite{sift} + LightGlue~\cite{lindenberger2023lightglue} & 7.2 & 10.3 & 0.0 & 0.0 \\
  RoMa v2~\cite{edstedt2026romav2harderbetter} & 34.4 & 49.9 & 1.0 & 3.1 \\
  Vaienti et al.~\cite{vaienti2025georeferencing} & 25.4 & 28.3 & 0.6 & 0.7 \\
  Wu et al.~\cite{wu2026deep} & 14.4 & 29.2 & 25.4 & 42.1 \\
  \bottomrule
\end{tabularx}

\end{table}
In this subsection, we examine how the correspondence-based alignment step responds to the style of the modern map and to the geometric differences that a coarse box can leave between the input and reference maps.
Fig.~\ref{fig:fine-robustness}a breaks the Cross-Style column of Tab.~\ref{tab:fine-splits} down into its ten styles.
The fine-tuned features of \methodname{} capture the structure that the styles share, which leads to more stable and accurate alignments than those of LoFTR~\cite{loftr}, the best baseline on the standard render.
Wu et al.~\cite{wu2026deep} and Gemini 3.7 Flash GCPs barely change across the styles, but stay far below \methodname{} on every style.

Fig.~\ref{fig:fine-robustness}b applies one transformation at a time, and \methodname{} performs consistently better under each of them.
Tab.~\ref{tab:supp-random} combines the three transformations at random in the Random protocol of Sec.~\ref{sec:supp-metrics}, which mimics the differences that a coarse box can leave between the two maps.
\methodname{} outperforms the baselines in both setups, under each transformation alone and under their combination.

\subsection{Composing Alignments through the Modern Map Anchor}
\label{sec:supp-composition}
Sec.~\ref{sec:gen-style-time} aligns two maps of the same place by composing their alignments to the modern map anchor, while the Cross-Era split of Tab.~\ref{tab:fine-splits} matches the two maps directly.
Tab.~\ref{tab:supp-composition} compares the two on the Cross-Era pairs, reusing the alignment of each map from the Standard split, with the modern map reference rendered over the ground-truth box, without matching again.
\methodname{} performs consistently in both inference setups, direct and composed, while outperforming the baselines in both.

\subsection{Training Augmentation}
\label{sec:supp-augmentation}
\begin{table*}[t]
  \centering
  \small
  \setlength{\tabcolsep}{4pt}
  \caption{\textbf{Fine-tuning with different augmentations.} We report PCK@2\% end to end (E2E) and with the ground-truth box on Standard, Cross-Style (mean $\pm$ standard deviation over the ten styles), the random transformations of Tab.~\ref{tab:supp-random} (Random) and Cross-Era, when the LoRA adapter is fine-tuned from pre-trained DINOv3 with different subsets of the augmentations of Sec.~\ref{sec:setup}: color jitter and horizontal flips of both maps, rotation of the input map, and cropping and zooming out of the modern map. The last row, with every augmentation, is the model of \methodname{} in Tabs.~\ref{tab:fine-e2e} and~\ref{tab:fine-splits}.}
  \label{tab:supp-augmentation}
  \begin{tabularx}{\linewidth}{@{}ccccc*{5}{>{\centering\arraybackslash}X}@{}}
  \toprule
  \multicolumn{5}{c}{Augmentation} & & \multicolumn{4}{c}{Ground-truth box} \\
  \cmidrule(lr){1-5} \cmidrule(lr){7-10}
  Jitter & Flip & Rot. & Crop & Zoom-out & E2E & Standard & Cross-Style & Random & Cross-Era \\
  \midrule
   &  &  &  &  & 51.7 & 85.1 & 81.3\,{\scriptsize$\pm$\,3.3} & 41.9 & 41.3 \\
  \checkmark & \checkmark &  &  &  & 46.3 & 84.7 & 82.3\,{\scriptsize$\pm$\,2.2} & 43.8 & 37.8 \\
  \checkmark & \checkmark & \checkmark &  &  & 37.0 & 80.1 & 78.3\,{\scriptsize$\pm$\,3.0} & 36.9 & 33.3 \\
  \checkmark & \checkmark &  & \checkmark &  & 71.8 & 88.7 & 86.0\,{\scriptsize$\pm$\,2.9} & 60.9 & 71.2 \\
  \checkmark & \checkmark &  &  & \checkmark & 46.7 & 79.0 & 79.7\,{\scriptsize$\pm$\,4.0} & 54.2 & 49.3 \\
  \checkmark & \checkmark &  & \checkmark & \checkmark & 70.9 & 88.8 & 84.9\,{\scriptsize$\pm$\,2.5} & 68.1 & 74.3 \\
  \checkmark & \checkmark & \checkmark & \checkmark & \checkmark & \textbf{73.3} & \textbf{92.4} & \textbf{88.6}\,{\scriptsize$\pm$\,2.8} & \textbf{79.0} & \textbf{77.6} \\
  \bottomrule
\end{tabularx}

\end{table*}
Sec.~\ref{sec:gen-style-time} attributes the robustness of \methodname{} in part to data augmentation, which Tab.~\ref{tab:supp-augmentation} verifies by ablating the augmentations used in fine-tuning.
We train six adapters anew from pre-trained DINOv3~\cite{dinov3} following Sec.~\ref{sec:setup}, each with a different subset of the augmentations enabled, evaluate them as in Tabs.~\ref{tab:fine-e2e} and~\ref{tab:fine-splits}, and compare them with our model, which uses every augmentation.
The model trained with all augmentations performs best in every column, which supports the claim of Sec.~\ref{sec:gen-style-time} that data augmentation contributes to the robustness of \methodname{}.

\subsection{Pseudo-Labeling with Training Set Only or Countries Excluding the Test Set}
\label{sec:supp-pseudo-outside-test}
\begin{table}[t]
  \centering
  \small
  \caption{\textbf{Pseudo-label training against five more epochs on the training split.} We extend Tab.~\ref{tab:pseudo-pairs}, which reports PCK@1\% per GCP, with a second row that continues the model of \methodname{} for the same five epochs on the original training pairs (\pairsO) alone, with the same schedule; Ep.\ counts the epochs trained after the model in the first row.}
  \label{tab:supp-pseudo-five-epochs}
  \setlength{\tabcolsep}{2.5pt}
\begin{tabular*}{\columnwidth}{@{\hspace{6pt}\extracolsep{\fill}}cccc@{\hspace{\tabcolsep}}c@{}|cccc@{\hspace{6pt}}}
  \toprule
  \pairsO & \pairsU & \pairsA & Ep. & & Standard & Cross-Style & Cross-Era & E2E \\
  \midrule
  \checkmark & $\times$ & $\times$ & 0 &  & 73.3 & 70.8 & 55.4 & 56.9 \\
  \checkmark & $\times$ & $\times$ & 5 &  & 75.0 & 71.6 & 54.0 & 58.2 \\
  \checkmark & \checkmark & $\times$ & 5 &  & \textbf{80.3} & 77.5 & 57.1 & 67.4 \\
  \checkmark & $\times$ & \checkmark & 5 &  & 75.9 & 73.2 & 60.8 & 64.1 \\
  \checkmark & \checkmark & \checkmark & 5 &  & 80.2 & \textbf{77.6} & \textbf{62.7} & \textbf{68.1} \\
  \bottomrule
\end{tabular*}

\end{table}
\begin{table}[t]
  \centering
  \small
  \caption{\textbf{Pseudo-label training without maps from the test countries.} We repeat Tab.~\ref{tab:supp-pseudo-five-epochs} with the pseudo-labeled maps restricted to maps from the full dataset outside the countries of the test split.}
  \label{tab:supp-pseudo-outside-test}
  \setlength{\tabcolsep}{2.5pt}
\begin{tabular*}{\columnwidth}{@{\hspace{6pt}\extracolsep{\fill}}cccc@{\hspace{\tabcolsep}}c@{}|cccc@{\hspace{6pt}}}
  \toprule
  \pairsO & \pairsU & \pairsA & Ep. & & Standard & Cross-Style & Cross-Era & E2E \\
  \midrule
  \checkmark & $\times$ & $\times$ & 0 &  & 73.3 & 70.8 & 55.4 & 56.9 \\
  \checkmark & $\times$ & $\times$ & 5 &  & 75.0 & 71.6 & 54.0 & 58.2 \\
  \checkmark & \checkmark & $\times$ & 5 &  & \textbf{81.3} & \textbf{77.6} & 58.3 & \textbf{67.4} \\
  \checkmark & $\times$ & \checkmark & 5 &  & 76.6 & 72.7 & 59.5 & 64.4 \\
  \checkmark & \checkmark & \checkmark & 5 &  & 78.9 & 76.6 & \textbf{63.9} & 66.2 \\
  \bottomrule
\end{tabular*}

\end{table}
Tab.~\ref{tab:supp-pseudo-five-epochs} adds a control that continues our model for the same five epochs as the pseudo-label rows of Tab.~\ref{tab:pseudo-pairs}, on the training split alone.
It does not lead to large performance gains, so the gains of the pseudo-label rows come from the pseudo-labeled pairs rather than from the longer training.

Tab.~\ref{tab:supp-pseudo-outside-test} repeats the pseudo-label rows in a setup where the pseudo-labeled maps come only from countries outside the test split.
Using pseudo-labels only from these countries also leads to performance gains similar to those in Tab.~\ref{tab:pseudo-pairs}.
This suggests that the gains do not come primarily from seeing maps of the test countries.

\section{Additional Qualitative Results}
\label{sec:supp-qualitative}
We provide an interactive visualization on our project page (\projectpage).
It compares the alignments produced by \methodname{}, DINOv3, and LoFTR with reference alignments derived from archived ground control points.
To inspect the overlays, open the project page and go to \emph{Interactive Comparisons}.
For \emph{Standard} and \emph{Cross-Style}, all three methods use the same MLLM-predicted geographic extent as a given input (Tab.~\ref{tab:fine-e2e}).
For \emph{Cross-Era}, each example is a pair of dated maps from the same area, and we show their direct alignment (Tab.~\ref{tab:fine-splits}).

\section{Applications: Reading Change through Time}
\label{sec:supp-reading-change}
We use \methodname{} to align maps from \datasetname{} to a shared modern reference frame, so that the same locations can be compared across time.
The interactive visualization on our project page (Sec.~\ref{sec:supp-qualitative}) also presents two applications of these alignments.

\noindent\textbf{Application: Map Timelapses:} Each timelapse shows how the same part of a city changed over time by fading between successive maps in chronological order. To do this, we select five cities, one from each of five continents (London, New York, Cairo, Mumbai and Melbourne), and search \datasetname{} for dated maps with overlapping coverage. We align each map to its corresponding archived modern reference using our method \methodname{}, crop the aligned sheets to a common area, and order them by date.

\noindent\textbf{Application: Map Storytelling:}
Each MLLM-generated story uses before-and-after maps to show what changed at specific places and connects those changes to a historical event.
For each of four selected historical events, we show two aligned maps from \datasetname{} alongside their shared modern reference. One map shows the area before the milestone and the other shows it afterward.
We prompt GPT-6.2 Astra~\cite{openai2026gpt62systemcard}, a multi-modal language model, with the aligned maps and a brief event description to draft a narrative, map captions, and place labels. We verify the historical details against the sources cited in each story and the landmark positions against the displayed maps.
A timeline shows the year recorded for each map alongside key dates in the historical event. Each landmark has a single numbered marker at corresponding positions on both maps and the modern reference, making changes at each site easier to trace over time and interpret in the historical context.

\FloatBarrier

\end{document}